\documentclass[11pt]{article}

\usepackage[final]{acl}

\usepackage{times}
\usepackage{latexsym}

\usepackage[T1]{fontenc}

\usepackage[utf8]{inputenc}

\usepackage{microtype}

\usepackage{inconsolata}

\usepackage{graphicx}
\usepackage{booktabs}

\title{Capturing the Informativeness of Spoken Code-Switched Conversations: A Case Study of Mandarin-English Discourse Styles}

\author{Ziyuan Chen \and Julia Hirschberg \\
        Department of Computer Science \\ Columbia University \\ New York, NY, USA \\ \texttt{ziyuan.chen@columbia.edu, julia@cs.columbia.edu}}

\usepackage{comment}

\usepackage{linguex}
\usepackage{CJKutf8}
\newcommand{\zh}[1]{\begin{CJK}{UTF8}{gbsn}#1\end{CJK}}

\usepackage{enumitem}

\begin{document}
\maketitle
\begin{abstract}

    Understanding how multilingual speakers manage conversational information flow requires moving beyond individual utterances to capture broader discourse dynamics. We introduce a novel framework for interpreting the informativeness of code-switched speech, and apply it to the Mandarin-English SEAME corpus. We combine acoustic-prosodic and discourse features, including dialogue acts, discourse topics, and code-switching (CSW) style metrics, through temporal transition modeling and graph embeddings, to identify four interpretable discourse states defined primarily by multilingual style, discourse content, and function. Transitions between these states suggest that informativeness fluctuates in structured, recurring patterns, implying that CSW is not a form of random stylistic variation, but rather a potential mechanism for managing information flow in multilingual speech. Such macro-level conversational dynamics could have implications for modeling multilingual speech in other language pairs and conversational settings.
\end{abstract}

\section{Introduction}

Speakers who alternate between multiple language varieties in speech or writing perform a multilingual phenomenon known as \emph{code-switching} \cite{poplack-1980}. Code-switching (CSW) can occur between or within utterances and is prevalent among the growing majority of global multilingual speakers, particularly in spontaneous, informal speech. While CSW has been linked to numerous motivating factors originating in sociolinguistics \cite{finnis2014}, morpho-syntax \cite{poplack1978syntactic, myers1993}, and paralinguistics \cite{bhattacharya24_interspeech, bhattacharya25_interspeech}, relatively few studies have applied a discourse-functional perspective toward explaining how and why people code-switch in speech. Without such a perspective, it is challenging to acquire the deep, contextually-grounded understanding of macro-level CSW patterns that is necessary for developing robust applications in interactive multilingual speech technologies.

We propose a new method for filling this gap in our discourse-functional understanding of multilingualism, and apply it to a corpus of naturally-occurring Mandarin-English speech \cite{seame}. We specifically explore a multimodal approach to modeling the conversational dynamics 
of spontaneous Mandarin-English speech that draws on discourse features 
alongside acoustic-prosodic cues. Our goals are to analyze the interplay of these feature groups in relation to higher-level discursive patterns, and to interpret
the form and function of various conversational styles of multilingual speech, such as content-bearing statements, reactive backchanneling, and topic negotiation. We frame our exploration around how these shape changes in \textit{informativeness}, 
which we operationalize as the relative prevalence of content-bearing vs. functional aspects of multilingual discourse behavior, indexed by content-bearing dialogue acts (e.g., statements) and topical specificity (e.g., \textit{Personal} topics), as well as reduced backchannel behavior. We thus treat informativeness as an interpretive discourse-functional construct rather than a direct measurement of semantic information content. Inspired by graph algorithms, our use of temporal transition modeling to capture informativeness enables examination of the \emph{spoken} dimension of such multilingual language production, which is relatively less represented in related work.

Although high-level discursive structure does not seem to be directly encoded by acoustic-prosodic cues in our data, our approach demonstrates that  multilingual conversational styles do primarily take on one of four interpretable discourse types. Transition patterns between these four discourse types suggest that the corpus is generally dominated by multilingual interactions of relatively low informativeness. Interactions between discursive and acoustic-prosodic aspects of CSW are modest overall, while certain kinds of monolingual speech produced within a broader multilingual context are particularly discursively distinct. Overall, our exploration reveals that a small number of discourse states captures the dynamics of multilingual informativeness and its flow in code-switched conversation. While these states can be partially inferred from acoustic-prosodic cues, these are mainly determined by patterns of CSW style and conversational function. Our contributions include a new conceptual framework for interpreting the discourse-functional aspects of CSW, and the methodological novelty of incorporating temporal and graphical representations for modeling speech production, which is atypical in language processing. We also create new discourse annotations of a Mandarin-English CSW corpus. Our work is a first step towards more nuanced and comprehensive insights into the discursive form and function of code-switched conversations; we hope that its extensions will apply these insights towards improved modeling of CSW in related real-world applications.




\section{Related Work}

Foundational work exploring the relationships between CSW and discourse aspects has noted the ambiguity inherent to deriving discursive meaning from code-switches, each of which can simultaneously perform multiple functions \cite{STROUD+1992+127+155}. Subsequent work has proposed taxonomies for disambiguating speaker motivations for CSW, including signaling changes in speech setting, listener, topic, and affect, as well as highlighting contrasts between direct and reported speech, and emphasized and parenthetical speech \cite{blom_and_gumperz, auer, lowi2005code}, with observations across various language pairs,  modalities, and speaker populations \cite{auer2003conversation, wei, Reyes01042004, ariffin2009code, das2012code, dey-fung-2014-hindi, begum-etal-2016-functions, liebscher_and_dailey, inas}.

More recent work has extended these discourse-functional explanations of \emph{why} speakers code-switch toward understanding \emph{how} fine-grained patterns of CSW are used to effectively express and achieve distinct discursive goals in bilingual speech \cite{bhattacharya-etal-2025-discourse, bhattacharya-etal-2025-code}. Advances in such studies of CSW have enabled valuable discourse-functional insights into multilingual language production. However, there remains room to apply more sophisticated modeling techniques involving the spoken modality, as well as richer and more generalizable representations of code-switched speech, such as the temporal, graph-based ones proposed in \citet{graph2vec} and  \citet{time2vec}, towards the exploratory \textit{multimodal} analysis of code-switched conversational dynamics. Given this gap, we ask the following \textbf{RQ: } To what extent do discourse \textit{and} acoustic-prosodic information together capture the macro-level conversational dynamics of code-switched speech, and how effectively can we model information flow using novel transition-based representations of dialogue?

\section{Corpus}

\begin{figure*}[h]
    \centering
    \includegraphics[width=0.9\linewidth]{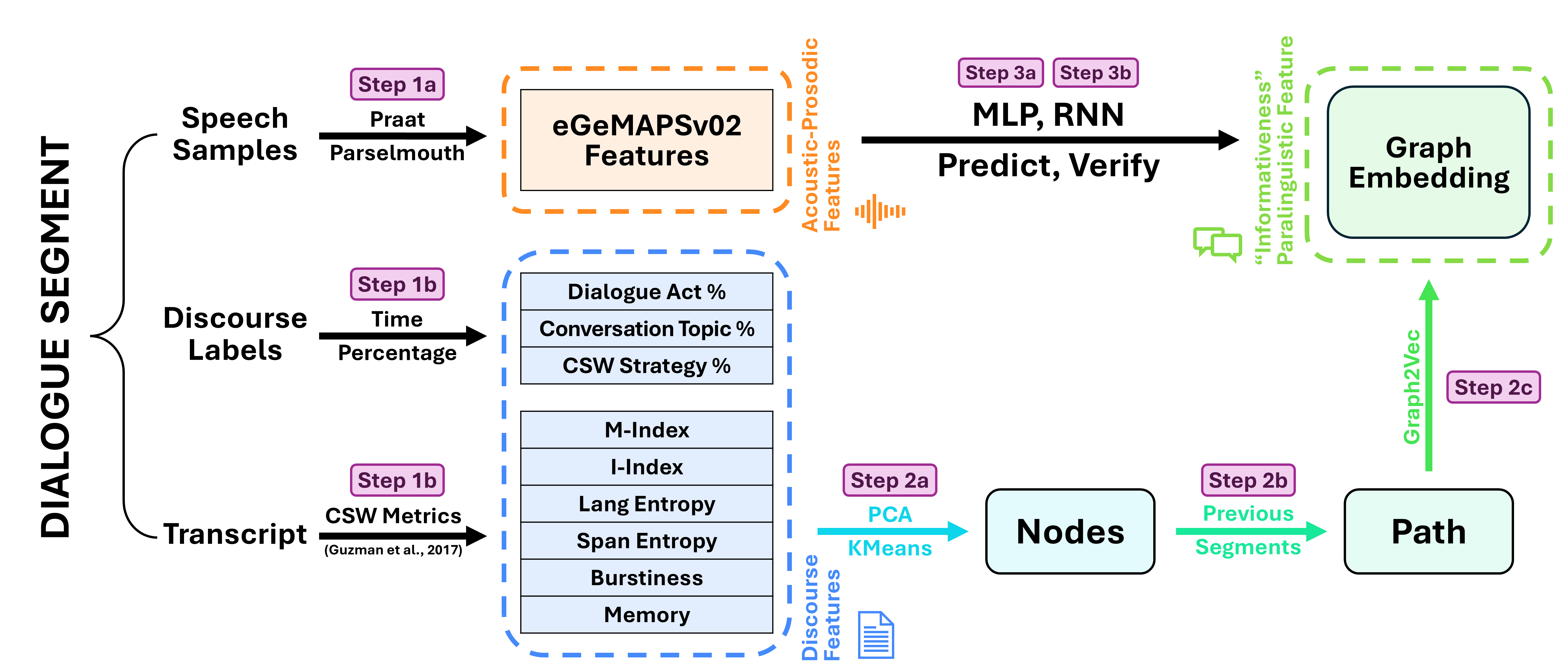}
    \caption{Illustrated methodological pipeline with each step labeled.}
    \label{fig:pipeline}
    \vspace{-3mm}
\end{figure*}

We examine the Mandarin-English Code-switching in South-East Asia (SEAME) corpus of spontaneous conversation \cite{seame}. This corpus is usable for research per the \href{https://catalog.ldc.upenn.edu/license/ldc-non-members-agreement.pdf}{LDC User Agreement for Non-Members}.  SEAME consists of 192 hours of speech and 110,000 transcribed utterances across
256 dialogues between 156 unique speakers from Singapore and Malaysia. All dialogues are spoken in an informal register and were recorded in either open-domain conversation or slightly more structured interview settings. Recordings comprise both monolingual and code-switched utterances, the latter of which are Mandarin-dominant with inter-sentential code-switches to English. The corpus-level token ratio of Mandarin to English is 1.54:1.

To this corpus, we add utterance-level annotations of dialogue acts (DAs), applying the Switchboard Dialogue Acts tag set \cite{Jurafsky-etal:1997} for conversational function and intent.\footnote{While Switchboard's broad categories transfer reasonably well across languages and modalities, including prior work on CSW \cite{bhattacharya-etal-2025-discourse}, future work could explore tag sets designed specifically for multilingual speech.} These span various types of statements, questions, answers, and backchannels, and enrich prior annotations of utterance-level discourse topics -- \emph{Academic}, \emph{Cultural}, \emph{Personal}, \emph{Professional}, and \emph{Other} --  and CSW strategies -- insertional, alternational, and other -- on this data \cite{bhattacharya-etal-2025-code}. The manual annotation task is highly time-intensive due to the size of the corpus and the need to listen to paired recordings to make labeling decisions for each utterance transcript. We accordingly label and utilize a 14\% subset of SEAME, corresponding to a Cohen's $\kappa$ of 0.788, i.e., substantial agreement, over 15,323 utterances between two  native speakers of Mandarin with first-language proficiency in English. Each annotator labeled the corpus independently; see Appendix~\ref{sec:app_annotation_instructions} for full instructions. Both volunteers were computer science graduate students who were compensated in course credit at the time of annotation. Ethics approval was not necessary for the annotation process. Within the subset of labeled SEAME utterances that we use, 51\% are code-switched, 16\% are monolingual English, and 33\% are monolingual Mandarin utterances. We intend to release these annotations upon publication.

\section{Methodology}
\label{sec:method}

\textbf{Overview. }We develop a multi-stage pipeline (Figure~\ref{fig:pipeline}) 
that aggregates local subtleties and global paralinguistic cues to capture intuitions about conversational information flow. We perform the following steps on pre-processed speech segments: 

\begin{enumerate}[label={}]
    \item[1a] Extract Acoustic-Prosodic Features (APF) from each audio recording.
    \item[1b] Extract Discourse Features (DF) from each transcript; check APF-DF correlations.
    \item[2a] Cluster data into several Types based on DF.
    \item[2b] Treating each Type as a node, plot a transition Path between Types for a sliding window of neighboring segments.
    \item[2c] Obtain a Graph Embedding (GE) of each Path.
    \item[3a] Predict concatenations of [Type frequencies, GE] from APF to assess GE explainability.
    \item[3b] Rerun prediction from APF of each segment \textit{and} its several preceding segments.
\end{enumerate}


\textbf{Pre-processing. }Inspired by ``shapelets'' \cite{shapelets, temporal_graphs} that model time series as transitions between many \textit{representative subsequences}, we loop through utterances and segment them into units to be processed.
To strike a balance between hyper-local granularity and trend differentiability while accounting for utterance length variation, we segment by \emph{time in seconds} rather than by utterance instances. 
We extend each segment until its duration is 5 seconds, resulting in coverage of either 1-2 long utterances, several fragmented ones, or a combination of both within a single segment. For each segment, we record the time percentage taken up by each represented DA group,
discourse topic category, language marker (monolingual \textit{en}, \textit{zh}, or CSW),
and CSW strategy type, if applicable. This creates a DF vector, which we pass downstream.




\textbf{Feature engineering and clustering. }From each audio segment, we extract the 88 acoustic-prosodic features in eGeMAPSv2, available under an open-source research license \cite{GeMAPS, eGeMAPS} (Step 1a); we choose this set for its balance between relatively low dimensionality and high representativeness in modeling paralinguistic and discursive aspects of speech across languages \cite{egemapsv2, choi-etal-2024-crosslinguistic}. Separately, since discursive and multilingual aspects of dialogue have been shown to interact in meaningful ways \cite{bhattacharya-etal-2025-discourse, bhattacharya-etal-2025-code}, we enhance the discourse-functional information in DF vectors via richer representations of multilingual features of conversation. We develop new vectors of ratio-based (M-index, I-index, language entropy) and time-course (burstiness, span entropy) measures of CSW in addition to a memory metric \cite{guzman17_interspeech}; these comprehensively model multilingual speech dynamics \emph{over time}, and indirectly capture aspects of discourse (Step 1b). We concatenate these to DF vectors and cluster the augmented DF vectors of segments into unique Types using the \verb|sklearn.cluster.KMeans| class, with K-Means++ initialization, a maximum of 300 iterations, and principal component analysis (PCA; Step 2a). We select the optimal number of clusters based on the elbow method and silhouette score.

\textbf{Graph algorithm.}
We use graph modeling to 
plot inter-segmental transition patterns between Types (Step 2b), and embed each Path with \textit{Graph2Vec} (Step 2c), an unsupervised algorithm that captures \emph{spatial} graph properties, e.g., connectivity and local clusters. We define and vary the node count and sliding window size hyperparameters between 4-32 and 5-9, respectively, to preserve local granularity following
the inherent smoothing effect of clustering; these hyperparameters allow control over the density of discourse information per segment and the influence of preceding segments on the current one in a given path. We concatenate Type frequency to GEs to distinguish between distinct nodes with identical graph embeddings due to having the same overall shape, despite having different individual composition. 

\textbf{Evaluation.}
We predict our new discourse graph embedding from APF, mining for cases where their correlation reflects our intuitions about conversational dynamics, using an 80/20 train/test split. We evaluate whether APF can predict the GE of a given segment (short-term scenario; Step 3a) through an MLP, and of a segment given several preceding ones (long-term scenario; Step 3b) using an RNN. Improved performance in the latter case would indicate that conversational context improves acoustic-prosodic predictability of discourse structure.
The MLP's two consecutive hidden layers have dimensions of 64 and 32 to match the GE. 
The RNN has the same number of layers as the sliding window size for aggregating transition paths, and hidden dimensions in each layer are set such that our MLP is equivalent to a 1-layer RNN, enabling comparison of results. 
Log-scale grid search identifies $LR = 10^{-4}$ as optimal for both; loss stabilizes after 100 epochs.
Each model has about 1K parameters and takes minutes to train on an Intel CPU.

\textbf{Hyperparameter selection. }All hyperparameters in our pipeline, including segment duration threshold, number of discourse clusters, PCA components, sliding window size, and neural model learning rate are selected via systematic empirical search rather than set \textit{a priori}, and are fully documented in Appendix~\ref{sec:app_hyperparams} to support reproducibility.

We will release our full pipeline code including preprocessing, clustering, graph embeddings, and neural model training scripts upon publication.




\section{Results}

We address our RQ in four stages, progressively connecting raw features to macro-level conversational dynamics corresponding to information flow.


\subsection{Weak coupling between acoustic-prosodic and discourse structure in SEAME}


When pre-processing utterances into fixed-length segments, the maximum segment duration hyperparameter determines aggregation granularity. Based on the Poisson-like distribution of actual segment durations, we set this to 5 seconds; this is the shortest threshold at which single utterances still dominate while spillover from long atomic utterances is minimized (see full analysis in Appendix~\ref{sec:app_segment_duration}). This enables us to process conversational data uniformly at an appropriate level of granularity.

\begin{figure*}[t]
    \centering
    \includegraphics[width=0.82\linewidth]{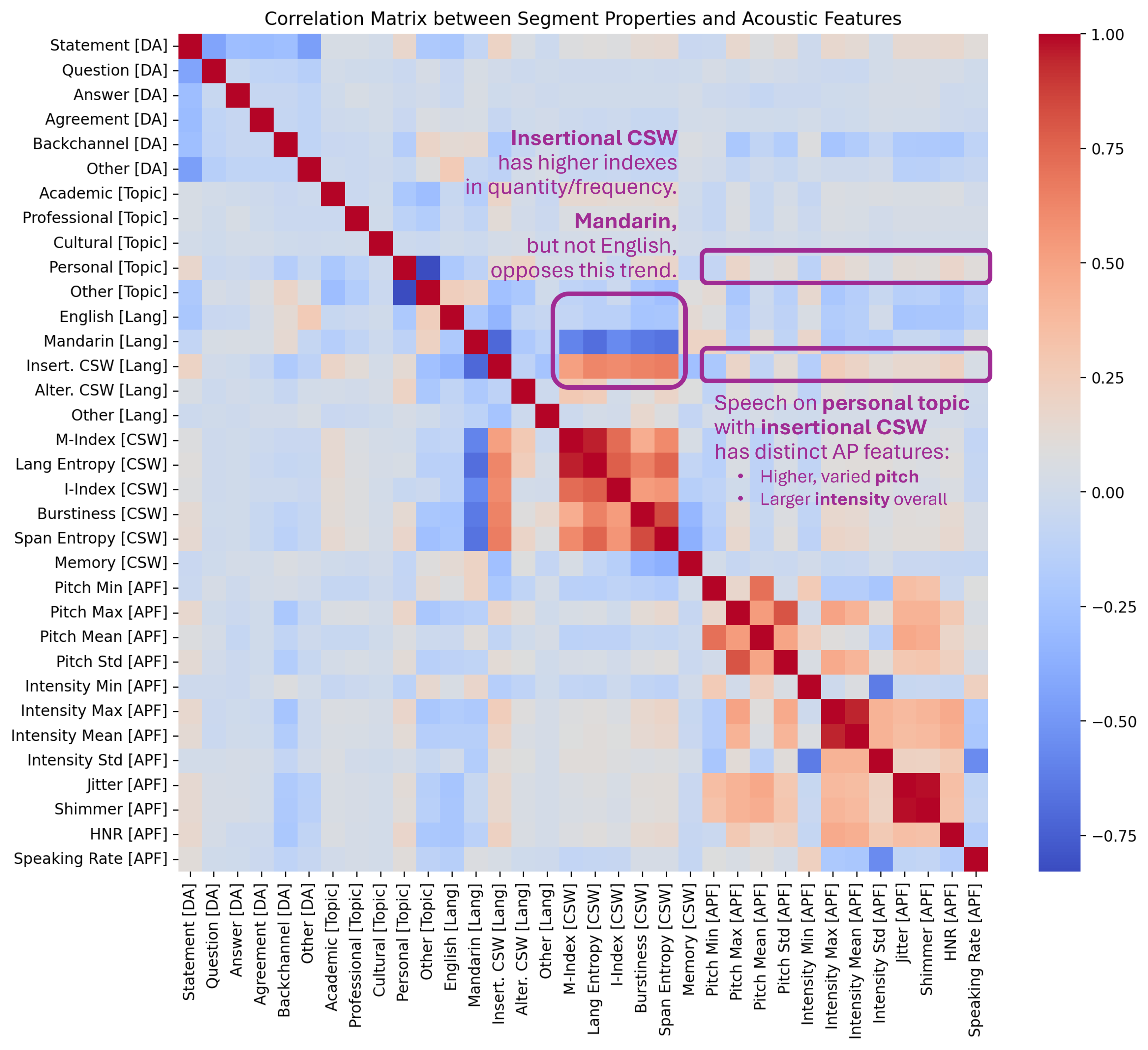}
    \caption{Pearson self-correlation matrix for concatenated acoustic-prosodic and discourse features. The upper-right and lower-left corners show the correlation between the two feature sets. Key observations are highlighted in situ.}
    \label{fig:apf_df_corr}
    \vspace{-3mm}
\end{figure*}

Next, we perform preliminary data exploration to check for correlations between extracted acoustic-prosodic and discourse features from each segment.
Since the eGeMAPSv02 feature set is large, we present only the acoustic-prosodic features with the strongest correlations\footnote{These are: minimum, maximum, mean, SD in intensity, pitch, and the first formant, as well as shimmer, jitter, HNR, MFCC, and speaking rate. See Figure~\ref{fig:apf_df_corr_full} for the complete visualization, including the many APF with near-zero correlations.} for clarity in Figure~\ref{fig:apf_df_corr}. As expected, we find that acoustic-prosodic and discourse features are only weakly correlated. Nonetheless, some interesting patterns emerge even at this preliminary stage.
First, highly integrated and irregular insertional CSW (i.e., code-switched utterances with high I-index and language entropy values) positively correlates with high M-index, 
burstiness, and language 
entropy values; these characterize high-quantity CSW that is aperiodic but consists of balanced code-switched spans of speech. In contrast, monolingual Mandarin utterances exhibit a negative association with these measures.
Also, utterances of insertionally code-switched statement-type DAs are weakly related to high pitch and intensity, while monolingual backchannels exhibit the opposite effect.
These observations 
provide preliminary intuitions on the representativeness of multilingual discourse features: M-index, I-index, language entropy, span entropy, burstiness, and the percentage of insertional CSW may likely be the key discerning features that determine the characteristic nature of a conversational segment.

In sum, while acoustic-prosodic and discourse features are weakly correlated in SEAME, CSW metrics and discourse features show stronger interactive patterns. This tentatively indicates that acoustic-prosodic cues are insufficient to characterize multilingual conversational information flow, which may instead require higher-level discourse structure representations. These observations motivate our subsequent search for discursive patterns of informativeness beyond individual features. 




\subsection{Discourse-state organization in multilingual SEAME conversation}
\label{sec:5.2a}

To better characterize different levels of informativeness beyond individual features of multilingual conversation, we next examine whether conversational segments cluster into distinct discourse states. If such states exist in SEAME, they should capture coherent combinations of CSW behavior, discourse topic, and dialogue function, effectively distinguishing between different conversational modes. To identify representative segment Types, we use $k$-means clustering.\footnote{In addition to partition-based $k$-means clustering, we attempt alternative approaches that produce either unstable or less interpretable partitions (details in Appendix~\ref{sec:app_cluster_baselines}).} Prior to doing so, since discourse features are inherently redundant, as time percentages within a class sum to 1 by definition, we first apply PCA to trim the embedding vector, retaining the first 10 PCs per a 90\% explained variance threshold (see details in Appendix~\ref{sec:app_pca}).

\begin{figure}[t]
    \centering
    \includegraphics[width=0.95\linewidth]{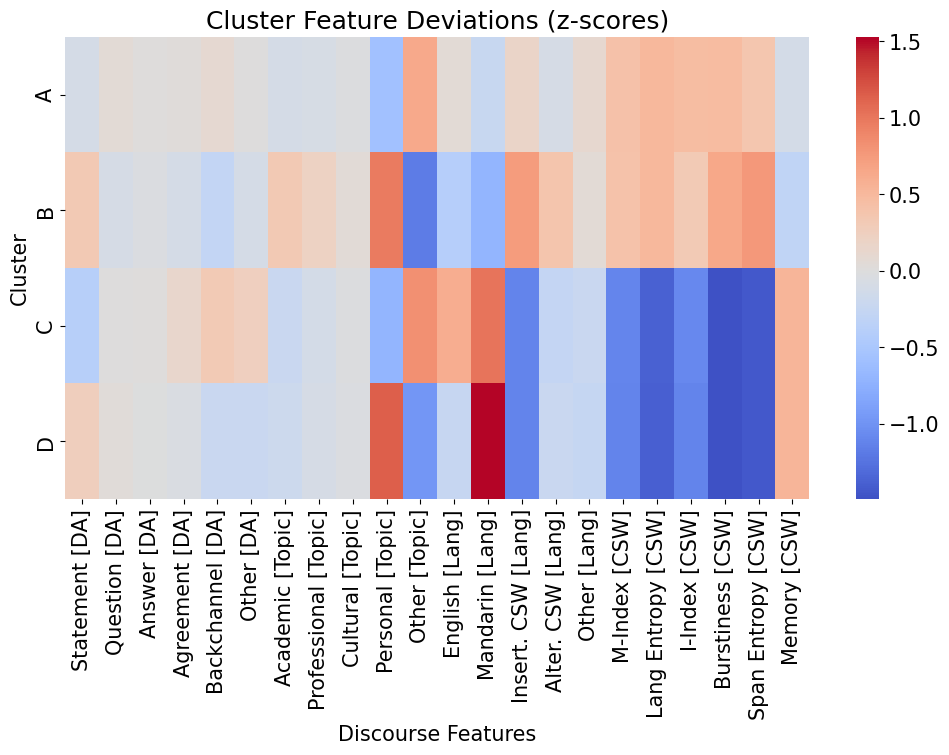}
    \caption{Visualized components of the four clusters.} 
    \label{fig:cluster_components}
    \vspace{-4mm}
\end{figure}

Following PCA, we fix the number of clusters at $k=4$, creating four distinct Types, and treat each of these as a node in a graph.
This provides the smallest partition that yields interpretable discourse states while preserving distinct conversational functions. For each cluster, we measure each dimension's importance by calculating the difference between the cluster centroid and the global mean in that dimension.
Inspecting each cluster's composition in this way, and then back-tracing to original features prior to PCA, reveals that segments of conversation group themselves into discrete discursive states defined by combinations of multilingual style, discourse topic, and DA. We can also identify the specific features characterizing each cluster in terms of the amount of informational content it carries (Table~\ref{tab:cluster_components_table_short} reports the highest-deviation features for each cluster; full statistics are in Appendix~\ref{sec:app_full_cluster_comp}, and visualization is in Figure~\ref{fig:cluster_components}). 

These four clusters consist of the following kinds of typical SEAME utterances: A) high-frequency CSW backchannels, characterized by elevated language entropy, burstiness, and I-index, and low \textit{Personal} topic prevalence; B) insertional-CSW utterances on \textit{Personal} topics, with the strongest positive deviation on the \textit{Personal} topic and insertional CSW and the strongest negative deviation on the \textit{Other} topic; C) monolingual backchannels, distinguished by strongly negative CSW metrics and elevated English and \textit{Other} topic prevalence; and D) Mandarin statements on \textit{Personal} topics, the most acoustically distinct cluster, with the highest Mandarin deviation and lowest burstiness and span entropy of all four Types. These four discourse states recur consistently across conversations and exhibit distinct, coherent, and interpretable interactional profiles, suggesting that SEAME dialogue is organized around a limited set of recurring conversational modes rather than highly variable utterance-level behavior. Importantly, discriminating dimensions correspond to those that dominate variance in our PCA implementation, suggesting that clustering reflects underlying structure in the feature space rather than artifacts of the clustering procedure.

\begin{table}[htbp]
    \centering
    \begin{tabular}{lr}
        \hline
        \textbf{Cluster A Feature} & \textbf{Deviation} \\
        \hline
        \textit{Personal} Topic    & -0.576637          \\
        Language Entropy           & 0.507084           \\
        Burstiness                 & 0.472085           \\
        I-Index                    & 0.458665           \\
        \hline
    \end{tabular}
    \begin{tabular}{lr}
        \hline
        \textbf{Cluster B Feature} & \textbf{Deviation} \\
        \hline
        \textit{Other} Topic       & -1.176975          \\
        \textit{Personal} Topic    & 0.970705           \\
        Insertional CSW            & 0.740505           \\
        \hline
    \end{tabular}
    \begin{tabular}{lr}
        \hline
        \textbf{Cluster C Feature} & \textbf{Deviation} \\
        \hline
        Burstiness                 & -1.489384          \\
        Span Entropy               & -1.438270          \\
        Language Span              & -1.374271          \\
        \textit{Other} Topic       & 0.824233           \\
        English                    & 0.600700           \\
        \hline
    \end{tabular}
    \begin{tabular}{lr}
        \hline
        \textbf{Cluster D Feature} & \textbf{Deviation} \\
        \hline
        Mandarin                   & 1.527334           \\
        Burstiness                 & -1.489384          \\
        Span Entropy               & -1.438270          \\
        \textit{Personal} Topic    & 1.138846           \\
        \hline
    \end{tabular}
    \caption{Highest-deviation features per cluster, reflecting deviation between in-cluster and global mean. Full statistics of cross-cluster patterns are in Appendix~\ref{sec:app_full_cluster_comp}.}
    \label{tab:cluster_components_table_short}
    \vspace{-4mm}
\end{table}

\begin{figure}[t]
    \centering
    \includegraphics[width=0.95\linewidth]{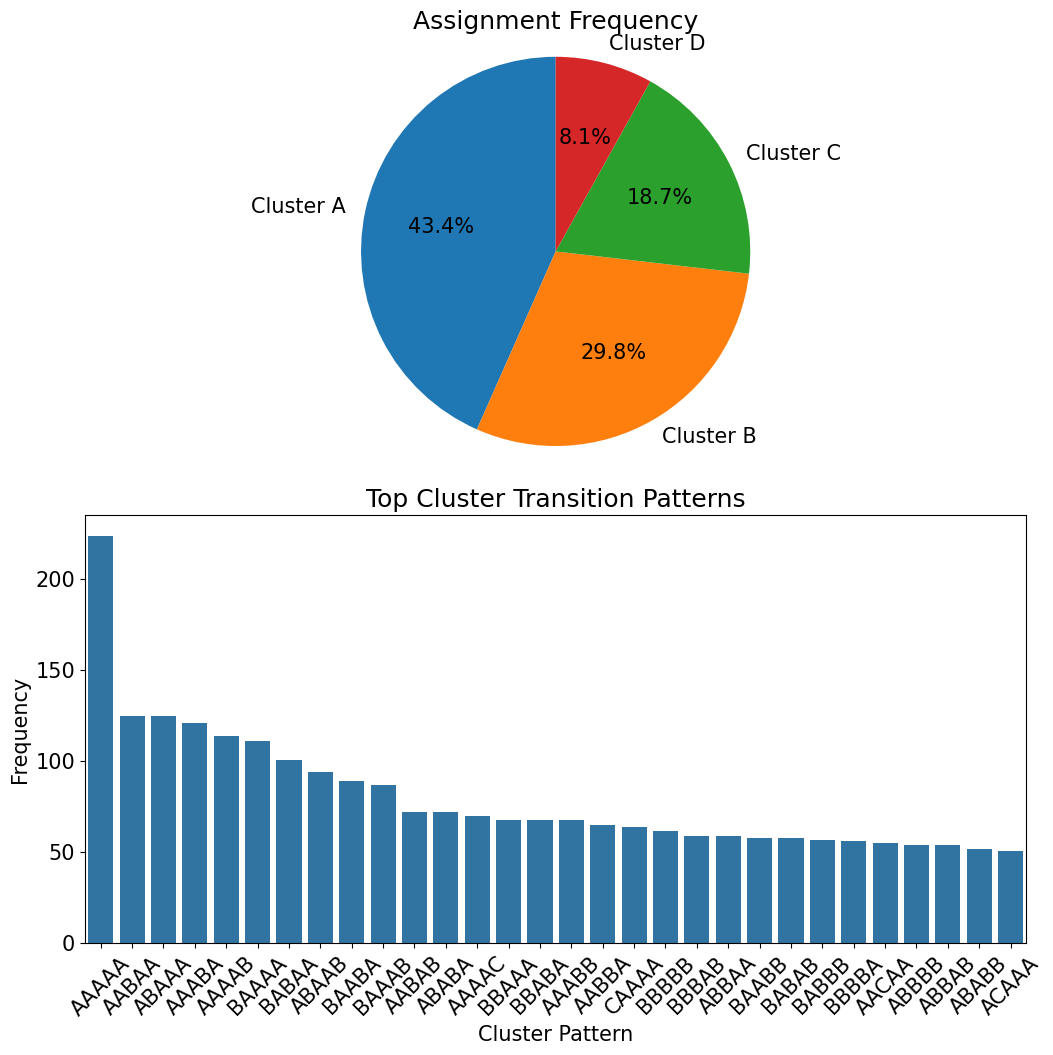}
    \caption{Frequency of clustered labels (top) and the transitional paths between them (bottom).}
    \label{fig:kmeans_assign}
    \vspace{-4mm}
\end{figure}



The following observations concern cluster-defining features (Table~\ref{tab:cluster_components_table_short}) as well as broader cross-cluster patterns (Table~\ref{tab:cluster_components_table} in Appendix~\ref{sec:app_full_cluster_comp}). Among the clusters involving code-switched utterances, the backchannels characterizing Cluster A involve far fewer utterances on \textit{Personal} topics and far more utterances on \textit{Other} topics compared to the insertionally code-switched utterances on \textit{Personal} topics that characterize Cluster B. This distinction aligns with our expectations of the possible forms and content of DAs with differing functions.
We also note that in Clusters C and D, the \textit{Other} topic is negatively correlated with statement-type DAs and \textit{Personal} topics. Since \textit{Other} is typically assigned to pure backchannels and undistinguishable utterances, this \textit{Personal/Other} tradeoff suggests a trend in monolingual speech, where there are clear topic-based boundaries between meaningful statements and those that effectively serve as verbal pauses.
These brief pauses are found within spoken segments, validating our segmentation method whose goal was to smooth such hyper-local aspects.

We also observe that Mandarin utterances form their own cluster (D), which, despite its small size, exhibits the most distinctive traits from the other three (visually, Cluster D is the ``long island'' at the lower side of PC1 in Figure~\ref{fig:pca_elbow}).
First, speakers in SEAME seem to prefer using monolingual Mandarin when discussing \textit{Personal} topics. This is different from utterances on \textit{Other} topics that are also expressed using monolingual English and CSW but are typically reactive backchannels.
In terms of informativeness, \textit{Personal} topics seem to be expressed more often when speakers intend to make small talk, which corresponds to moderate informativeness.
Thus, we infer that language choice may affect the topic of discussion, echoing related findings \cite{bhattacharya-etal-2025-code}.

Overall, Clusters A and C, which represent 43.4\% and 18.7\% of our data (Figure~\ref{fig:kmeans_assign}; top), contain low-(explicit)-information segments of backchannels, short acknowledgments, \textit{Other} topics, and, in A's case, rich CSW. We speculate that while these carry relatively little content-based information, they may serve an important discursive role in maintaining engagement, managing turn-taking, or showing alignment with the interlocutor. On the other hand, moderate-to-high-information segments are in Clusters B and D, which represent 29.8\% and 8.1\% of the data, and contain topically specific statements, longer utterances, and more stable language choice.\footnote{Even though Cluster B contains CSW, these utterances are less richly code-switched than those in Cluster A, making Cluster B utterances \textit{relatively} more stable in language choice.} These appear to serve more of a content-bearing function, perhaps to introduce ideas, develop topics, and advance conversation. These distinctions suggest that 
SEAME conversation is organized around recurring discourse modes that regulate how conversational focus and informativeness fluctuate over time, and that CSW may help structure such fluctuations.\footnote{We confirm the importance of CSW features' contribution via a supplementary ablation experiment: excluding CSW cues substantially reduces the structure and interpretability of the resulting discourse state clusters (Appendix~\ref{sec:app_ablation}).}

While the clusters themselves capture recurring local discourse configurations, conversational structure also depends on how speakers move between these states over time. We therefore next examine transition dynamics between discourse states to investigate whether multilingual conversation exhibits recurring higher-level interactional structure.

\subsection{Transition dynamics and information flow between SEAME discourse states}
\label{sec:5.2b}


We identify discourse structure above the segment level by modeling transitions between discourse states using sliding windows over the five preceding segments.  
The resulting transition Paths reveal that SEAME conversation is dominated by recurring runs of low-information interactional behavior: Type-A segments alone account for 39\% of prevalent paths (Figure~\ref{fig:kmeans_assign}; bottom), reflecting extended sequences of reactive backchannels (A-A-A-A-A) and conversational maintenance typical of spontaneous dialogue.
At the same time, these paths are often interrupted by Type-B and Type-C segments (20\% each), indicating periodic shifts toward more content-bearing or topically focused discourse.\footnote{We report all transition sequence counts in Table~\ref{tab:cluster_freqs}.}


We also observe that 43\% of prevalent sequences contain both Type-B and Type-C segments, which frequently occur near transitions between more and less content-bearing discourse.
Since Clusters A and B differ in frequency of \textit{Personal} topics while Clusters A and C differ in CSW amount, this suggests that speakers may jointly modulate topic focus and multilingual style over the course of interaction.
Manual inspection suggests that these sequences often coincide with others like A-A-C-B-A\footnote{We highlight this as qualitatively interesting rather than prevalent: triple-Type sequences only arise when speakers shift between highly and less informative topics, so even the most common (A-A-C-B-A, $n = 48$, 0.58\%) is dwarfed by within-topic double-Type transitions, which each exceed 50 (0.60\%) and collectively account for 43.4\% of sequences.} that reflect topic negotiation or conversational reorientation, where speakers briefly reduce topical specificity through acknowledgments, fragmented statements and offers, or turn-management behavior before introducing new conversational content.


Taken together, these transition patterns suggest that multilingual conversation in SEAME is organized around a limited set of recurring discourse modes whose interactions regulate fluctuations in conversational informativeness.
Extended runs of backchannels and acknowledgments maintain interactional continuity, while occasional transitions into statement-heavy discourse enable topic development and shifts in conversational focus.
The recurrence and internal coherence of these transition paths further support our interpretation of the clusters as meaningful discourse states rather than arbitrary partitions of the feature space.



\subsection{Acoustic-prosodic recoverability of discourse structure in SEAME}
\label{sec:5.3}

\begin{figure}[t]
    \centering
    \includegraphics[width=0.95\linewidth]{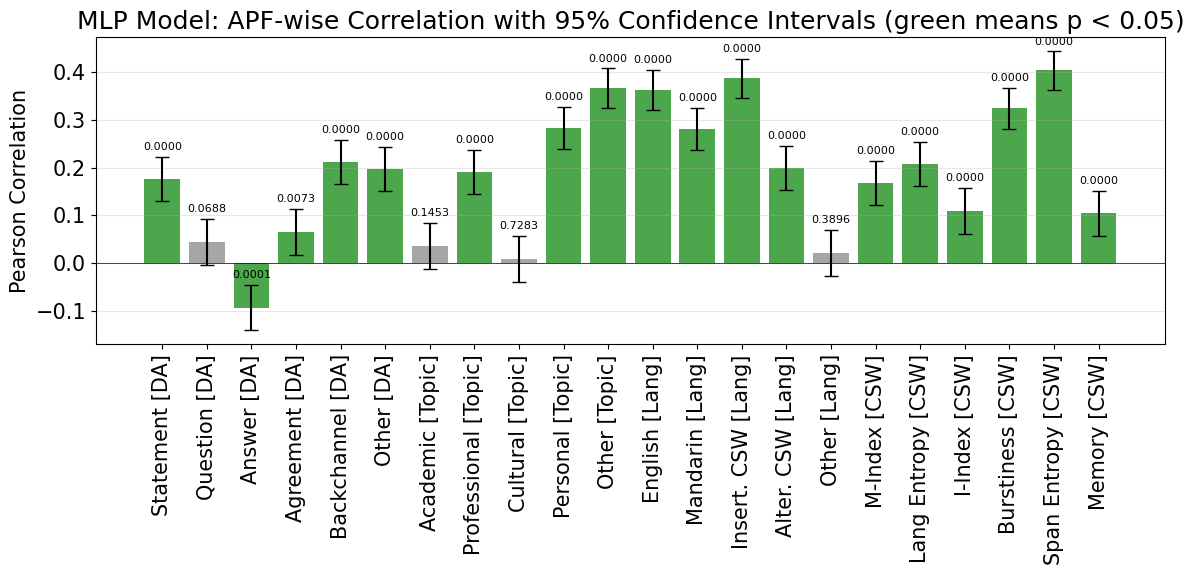}
    \includegraphics[width=0.95\linewidth]{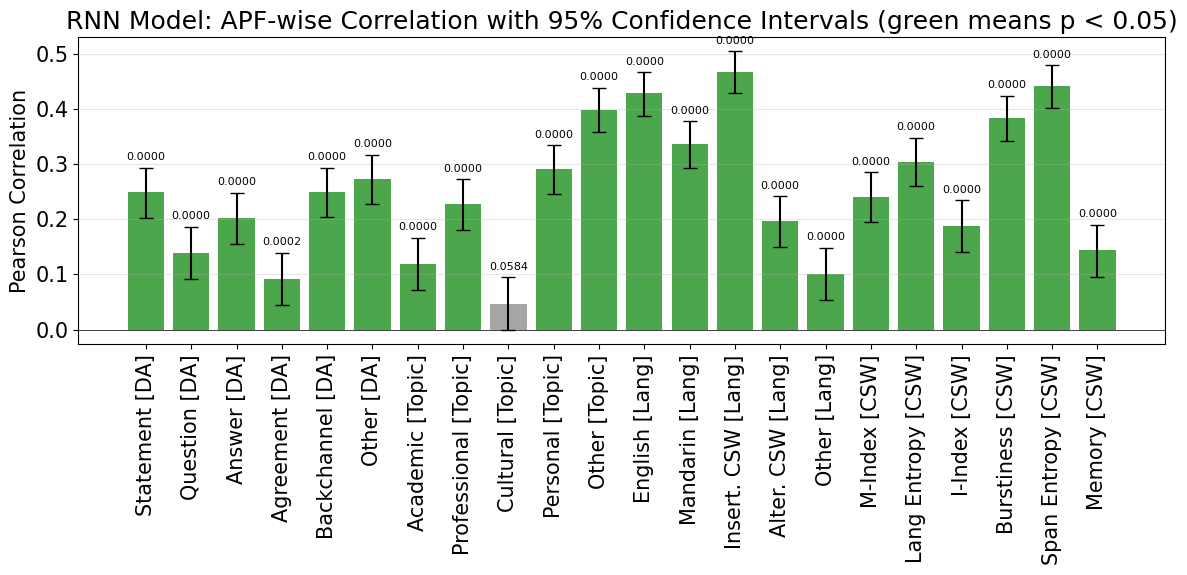}
    \caption{Correlations between true and predicted GEs with 95\% confidence intervals for MLP (top) and RNN (bottom) models. Green indicates $p<0.05$.}
    \label{fig:rpci}
    \vspace{-4mm}
\end{figure}

After applying the Weisfeiler-Lehman subtree hashing algorithm \cite{wl_hashing} from Graph2Vec
to obtain 32-dimensional spatial embeddings of the most prevalent transition paths,
we examine whether acoustic-prosodic cues can predict graph representations of these discursive structures using neural networks.
From the MLP (short-term) and RNN (long-term) approaches described in Section~\ref{sec:method},
we find a weak Pearson correlation ($r = 0.185$) averaged across all dimensions between the true and predicted graph embeddings in the short-term case, and a slight improvement ($r = 0.251$) in the long-term case.\footnote{Across 10 identical-hyperparameter runs, $r$ varies $\pm 0.05$.}
We plot the correlation coefficients, $p$-values, and 95\% confidence intervals of all APF in Figure~\ref{fig:rpci}.

These correlations suggest that multilingual conversational structure is not completely recoverable from acoustic-prosodic cues, motivating the kind of discourse-level modeling we implement.\footnote{Supplementary mixed-effects analyses further suggest that certain acoustic-prosodic cues, particularly jitter and shimmer, show partial associations with discourse state membership, though these cues remain substantially weaker than discourse-functional structure overall (Appendix~\ref{sec:app_lme}).} Cluster D is an exception, where lower prediction error suggests more consistent acoustic-prosodic signatures of monolingual Mandarin statements, which point to a relatively stable discourse configuration where language choice and content-bearing function co-occur reliably. Since Cluster D constitutes only 8.1\% of segments, we  interpret this result  cautiously; while its internal coherence may partly explain why a small sample suffices to produce a stable acoustic profile, findings on Cluster D should be treated as preliminary pending validation on larger samples.

Supplementary validation analyses show that our discourse-state representations correlate strongly with existing transcript-level informativeness proxies such as type-to-token ratio and lexical density, while also capturing conversational structure beyond acoustic-prosodic baselines (Appendix~\ref{sec:app_validation}).

Overall, these findings suggest that discourse-functional structure constitutes the primary signal organizing conversational dynamics in SEAME, while acoustic-prosodic cues capture only partial information about these higher-level discourse states. Graph-based transition representations further reveal recurring conversational patterns that are not observable from isolated utterances alone. 

\section{Conclusion}

Our analysis of part of the SEAME corpus suggests that these Mandarin–English conversations are structured around a small set of recurring discourse states shaped primarily by multilingual style, discourse function, and topic, rather than acoustic-prosodic cues alone. Transitions between these states appear to regulate fluctuations in conversational informativeness: highly code-switched segments often serve interactional functions such as backchanneling or topic negotiation, whereas more monolingual segments are associated with sustained content-bearing discourse.

More broadly, our findings suggest that CSW conversation is not a random mixture of languages and DAs, but rather a structured, dynamic discourse phenomenon governed by recurring interactional patterns through which speakers manage topic development, engagement, and conversational focus over time. By combining clustering with graph-based transition modeling of multilingual dialogic discourse states, our framework offers a new perspective on how bilingual speakers organize conversational structure and regulate fluctuations in informativeness during spontaneous interaction.



\section*{Limitations and Future Work}

Based on our findings, we argue that applying temporal transition modeling and graph embeddings to study discursive patterns in multilingual speech could enable more nuanced and comprehensive insights into spoken conversational dynamics. Our work is a first, exploratory step that focuses on a single language pair within a substantial subset of the SEAME corpus. Though we do not know the extent to which our findings generalize to the whole corpus, to Mandarin-English from other cultural contexts, or to language pairs involving different language families, our study invites new research that can adapt our language-agnostic framework to other languages and cultural settings as well as larger datasets. We plan to conduct such work in the future. Further extensions of our work could study methods for further enriching the representations of discourse features in spoken CSW.

Due to a lack of access to CSW corpora, particularly those
containing highly time-intensive, manual discourse-level and CSW style annotations, our work makes use of the best currently available resources and serves as a
reasonable initial step towards understanding information flow and discourse dynamics in code-switched speech production. We are very interested in ultimately replicating our analyses on other datasets, but also note that direct comparisons may be difficult since the categories and distributions of discourse aspects may differ across datasets.

Related to data concerns, we acknowledge that the distributions of monolingual English and Mandarin are not balanced within our labeled subset of the corpus. These nonetheless constitute statistically valid sample sizes of about 2.5k and 5k utterances, respectively, and reflect the overall distribution of these languages within the entire SEAME corpus. While balanced samples could allow for greater control in analysis and interpretation, this is rare in spontaneous speech corpora like SEAME, since specifying the language of production at data collection time would interfere with the spontaneity of the speech to be studied.

Separately, our methodological pipeline relies on several empirically motivated hyperparameter choices, the most consequential of which are segment duration, sliding window size, and node count. While we selected these systematically via distributional analysis, silhouette scores, and grid search, respectively, they remain approximations, and finer or coarser values could surface different discourse patterns or alter the granularity of cluster boundaries. We particularly note that sliding window size directly controls the influence of preceding segments on the current path embedding; future work should conduct a formal sensitivity analysis to quantify how variation in this parameter affects the interpretability and stability of the resulting discourse states. Similarly, our 5-second segmentation threshold is calibrated to the SEAME corpus and may require re-tuning for datasets with different utterance-length distributions or recording conditions. Specifically, our segmentation method focuses on durations of individual segments, rather than natural linguistic boundaries such as utterance turns or prosodic phrases.
Since it is common in undirected recording settings, like that of the SEAME corpus, for speakers to engage in crosstalk, such linguistic units can become extremely noisy and fragmented due to overlap between speakers' voices. We accordingly do not use these in the present study, but acknowledge that including such signals could potentially improve the acoustic continuity of segments and contribute to the interpretability of hyper-local conversational dynamics.

Finally, we do not compare our graph embedding approach against simpler sequential baselines, such as hidden Markov models over discourse label sequences \cite{bhattacharya-etal-2025-discourse}, which could capture transition dynamics with fewer representational assumptions. While our choice of graph-based modeling is motivated by its ability to represent spatial properties of transition paths, such as connectivity and local clustering, which sequential models do not naturally encode, future work should evaluate whether these representational advantages translate to measurable performance gains over alternatives.

\section*{Ethical Considerations}
This study was conducted exclusively on secondary
data, and did not require human experiments. We
did not access any information that could uniquely
identify individual users within the corpus, as its
original authors de-identified all speakers (outlined in the corpus documentation). Though
we did not collect the data used in this work, we
note that all participants in the original corpus had
consented to sharing the data that we analyze in
our study.

While this work is mainly exploratory and thus has few associated risks at the current stage, our framework for examining information flow in multilingual conversation, and others in the same style, could theoretically be misused to surveil or profile multilingual speakers when tied to specific downstream applications. Care should accordingly be taken in deployment contexts involving minority language communities.

\section*{AI Assistant Use Disclosure}

The authors acknowledge the use of ChatGPT and Claude for assistance with polishing the language of the paper and paraphrasing our original content.

\newpage
\bibliography{custom}

\newpage
\appendix

\section{Appendix}
\label{sec:appendix}

\subsection{Annotation instructions}
\label{sec:app_annotation_instructions}

\textit{Please label each utterance of the corpus with its most appropriate dialogue act, choosing from the Switchboard Dialogue Acts tag set for conversational function and intent. See Table~\ref{tab:da_list} below for the complete list of possible dialogue act labels. You will likely need to listen to the corresponding audio recording for each utterance to make a labeling decision, particularly in ambiguous cases. }

\begin{table}[h!]
    \footnotesize
    \centering
    \begin{tabular}{ ccc }
        \toprule
        \textbf{DA}                             & \textbf{Label} \\
        \midrule
        Statement-non-opinion                   & sd             \\
        Acknowledge (Backchannel)               & b              \\
        Statement-opinion                       & sv-fx          \\
        Agree/Accept                            & aa             \\
        Abandoned | Turn-Exit | Uninterpretable & \%             \\
        Appreciation                            & ba-fe          \\
        Yes-No-Question                         & qy             \\
        Non-verbal                              & x              \\
        Yes answers                             & ny             \\
        Conventional-closing                    & fc             \\
        Uninterpretable                         & \%             \\
        Wh-Question                             & qw             \\
        No answers                              & nn             \\
        Response Acknowledgement                & bk             \\
        Hedge                                   & h              \\
        Declarative Yes-No-Question             & qy$\verb|^|$d  \\
        Other                                   & fo-o-fw-by-bc  \\
        Backchannel in question form            & bh             \\
        Quotation                               & $\verb|^|$q    \\
        Summarize/reformulate                   & bf             \\
        Affirmative non-yes answers             & na             \\
        Action-directive                        & ad             \\
        Collaborative Completion                & $\verb|^|$2    \\
        Repeat-phrase                           & b$\verb|^|$m   \\
        Open-Question                           & qo             \\
        Rhetorical-Questions                    & qh             \\
        Hold before answer/agreement            & $\verb|^|$h    \\
        Reject                                  & ar             \\
        Negative non-no answers                 & ng             \\
        Signal-non-understanding                & br             \\
        Other answers                           & no             \\
        Conventional-opening                    & fp             \\
        Or-Clause                               & qrr            \\
        Dispreferred answers                    & arp-nd         \\
        3rd-party-talk                          & t3             \\
        Offers, Options, Commits                & oo-co-cc       \\
        Self-talk                               & t1             \\
        Downplayer                              & bd             \\
        Maybe/Accept-part                       & aap-am         \\
        Tag-Question                            & $\verb|^|$g    \\
        Declarative Wh-Question                 & qw$\verb|^|$d  \\
        Apology                                 & fa             \\
        Thanking                                & ft             \\
        \bottomrule
    \end{tabular}
    \caption{Set of dialogue acts taken from the Switchboard Dialogue Acts tag set.}
    \label{tab:da_list}
\end{table}

\subsection{Hyperparameter selection overview}
\label{sec:app_hyperparams}

The maximum segment duration (5s) was chosen based on the distribution of actual segment durations, which approximates a Poisson distribution; at this threshold, single-utterance segments dominate while spillover from long atomic utterances is minimized (see Appendix~\ref{sec:app_segment_duration}). The number of discourse clusters ($k=4$) was selected via the elbow method and silhouette score, as the smallest partition yielding interpretable and functionally distinct discourse states (Figure~\ref{fig:kmeans_elbow}). The number of PCA components retained (10) corresponds to a 90\% explained variance threshold (Appendix~\ref{sec:app_pca}). For the graph algorithm, sliding window size of inter-cluster transitions was varied over 5-9; a window of 5 was selected to preserve local granularity while smoothing hyper-local noise introduced by clustering. The neural model learning rate ($10^{-4}$) was identified via grid search on a log scale, with loss stabilizing after approximately 100 epochs. We provide a summary of all hyperparameter choices and selection criteria in Table~\ref{tab:hyperparameters}.

\begin{table*}[h]
    \centering
    \small
    \begin{tabular}{p{3.5cm} p{1.8cm} p{6.5cm}}
        \toprule
        \textbf{Hyperparameter}    & \textbf{Value} & \textbf{Selection Method}                                                                                                                \\
        \midrule
        Maximum segment duration   & 5 seconds      & Poisson distribution analysis; minimizes spillover while preserving single-utterance dominance (Appendix~\ref{sec:app_segment_duration}) \\
        \addlinespace
        PCA components retained    & 10             & 90\% explained variance threshold (Appendix~\ref{sec:app_pca})                                                                           \\
        \addlinespace
        Clustering algorithm       & $k$-Means      & Silhouette score (Appendix~\ref{sec:app_cluster_baselines})                                                                              \\
        \addlinespace
        Number of clusters ($k$)   & 4              & Elbow method + silhouette score (Figure~\ref{fig:kmeans_elbow})                                                                          \\
        \addlinespace
        Graph sliding window size  & 5 segments     & Balances local granularity with smoothing of hyper-local noise                                                                           \\
        \addlinespace
        Neural model learning rate & $10^{-4}$      & Log-scale grid search; loss convergence at ${\sim}100$ epochs                                                                            \\
        \addlinespace
        MLP hidden dimensions      & 64, 32         & Matched to 32-dimensional GE output; ${\sim}$1K parameters total                                                                         \\
        \bottomrule
    \end{tabular}
    \caption{Summary of hyperparameter values and their selection criteria across the methodological pipeline.}
    \label{tab:hyperparameters}
\end{table*}

\subsection{Segment duration tuning for data pre-processing}
\label{sec:app_segment_duration}

\begin{figure}[t]
    \centering
    \includegraphics[width=\linewidth]{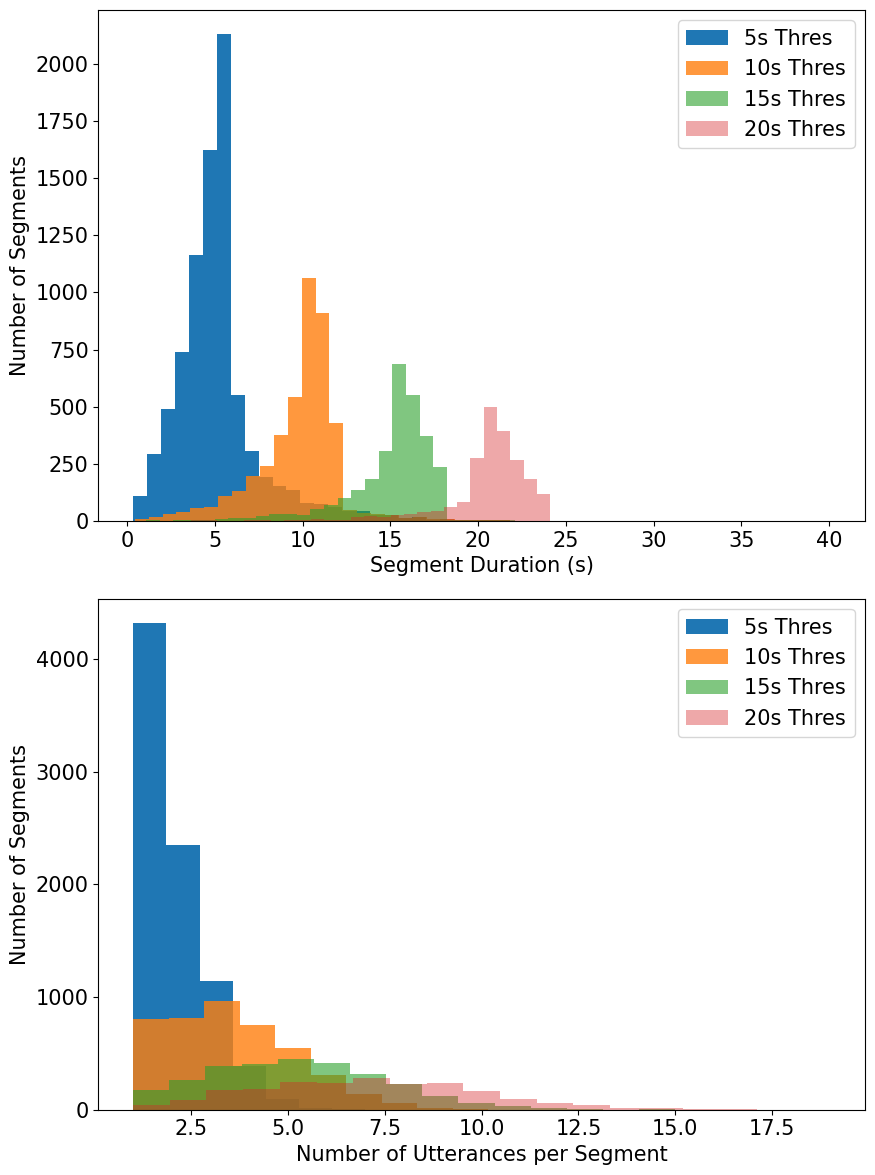}
    \caption{Segment statistics for tuning the duration threshold hyperparameter: distribution of segment durations (top) and utterance counts per segment (bottom).}
    \label{fig:segdur_v_segn}
\end{figure}

Our primary goal when segmenting utterances is to aggregate short utterances, a large portion of which are fragmented backchannels, into the same scale as long-form statements. The segment duration threshold, beyond which a forced break occurs, therefore determines the rate at which we process a conversation. 
We tune this hyperparameter by examining the distribution of actual segment durations (Figure~\ref{fig:segdur_v_segn}), which appears to approximate a Poisson distribution, and choose a maximum duration of 5 seconds for two reasons. First, segments have the least spillover into a region above this threshold value for very long atomic utterances, indicating effective aggregation. Second, segments containing a single utterance still dominate at this threshold value, doubling the number of those with two utterances and reflecting the retention of local granularity. This is in contrast to the 10-second case, for instance, where segments containing 1, 2, and 3 utterances have comparable counts of about 1000 each. Figure~\ref{fig:segdur_v_segn} illustrates these distributions across different threshold conditions.

\subsection{Full correlation matrix comparing acoustic-prosodic and discourse features}
\label{sec:app_full_correlation_matrix}

\begin{figure*}[t]
    \centering
    \includegraphics[width=\linewidth]{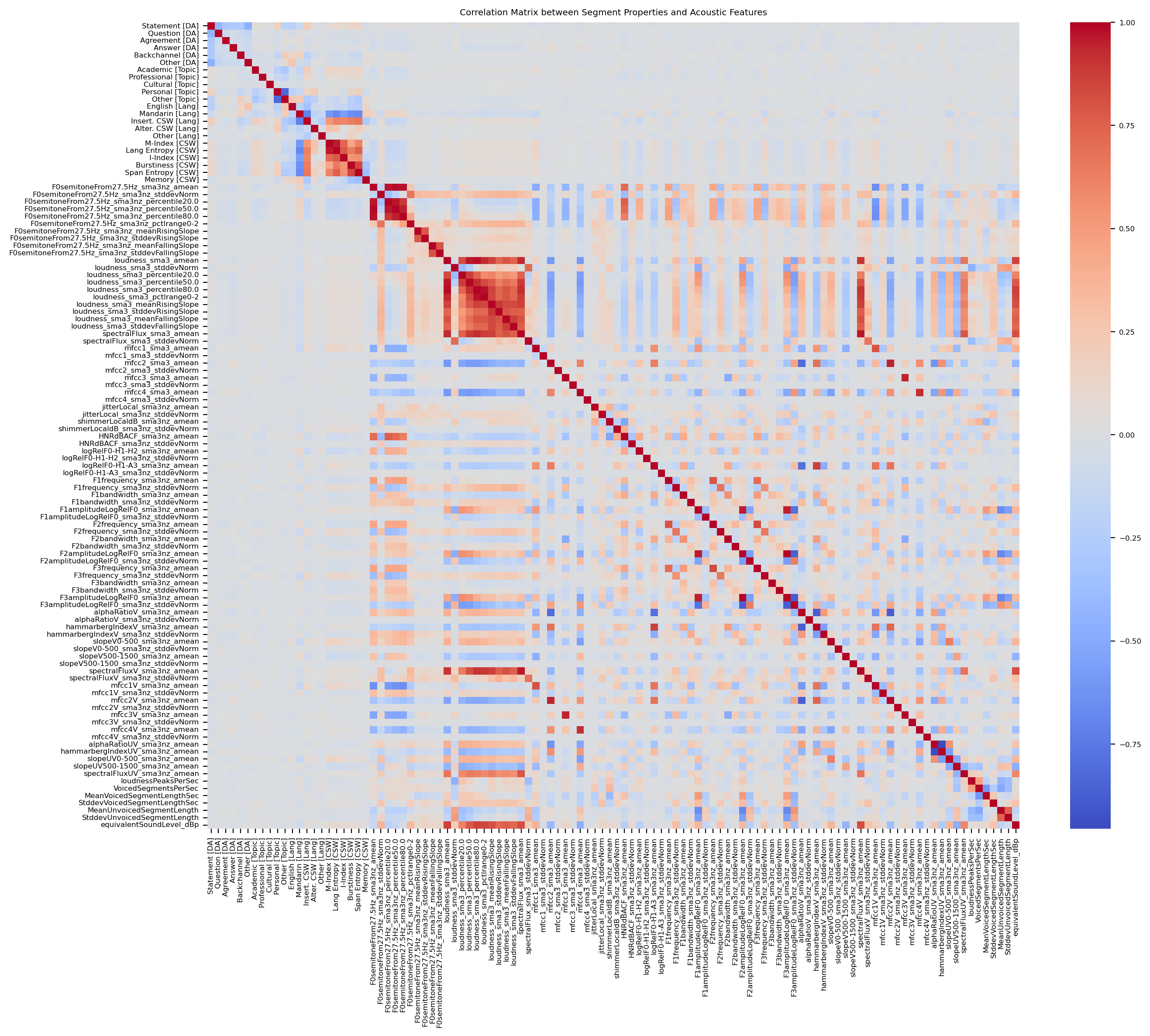}
    \caption{Pearson self-correlation matrix for all acoustic-prosodic and discourse features.}
    \label{fig:apf_df_corr_full}
    \vspace{-3mm}
\end{figure*}

We include a complete visualization of the Pearson self-correlation matrix for all 22 discourse features and the entire eGeMAPSv2 set of 88 acoustic-prosodic features in Figure~\ref{fig:apf_df_corr_full}. Note the recurring correlation pattern within each subset (pitch, intensity, MFCC, etc.) of acoustic-prosodic feature, which indicates redundancy.

\subsection{PCA analysis on discourse features}
\label{sec:app_pca}

\begin{figure}[t]
    \centering
    \includegraphics[width=\linewidth]{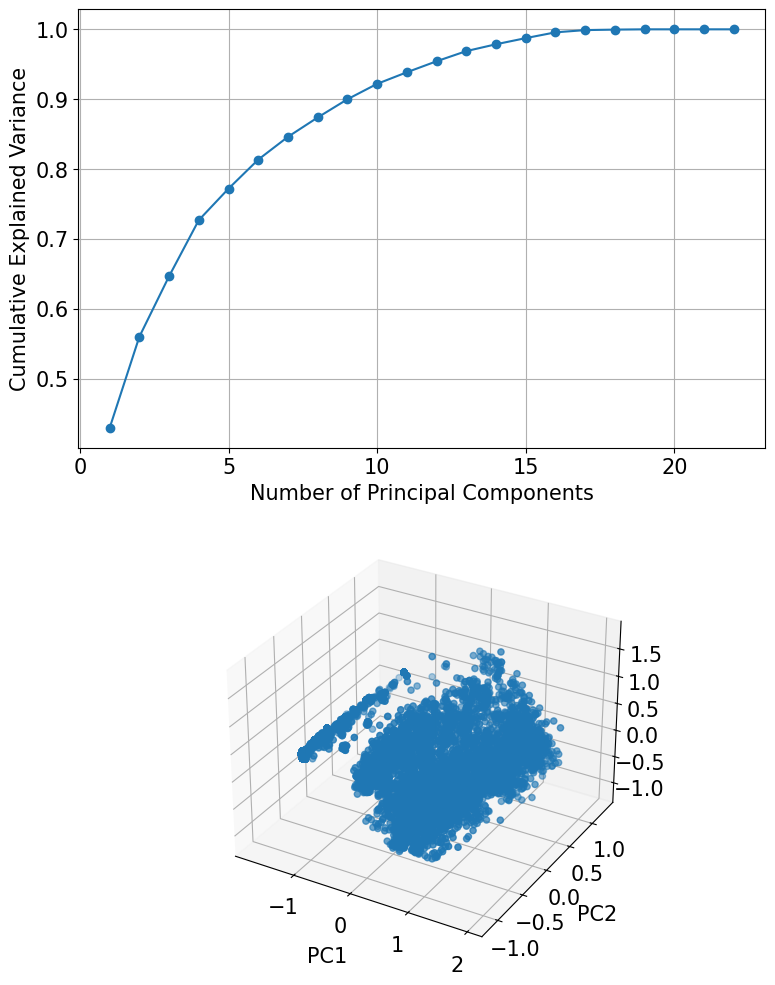}
    \caption{PCA elbow plot of explained variance (top), and 3D scatter plot of the first 3 PCs (bottom).}
    \label{fig:pca_elbow}
\end{figure}

\begin{figure}[t]
    \centering
    \includegraphics[width=\linewidth]{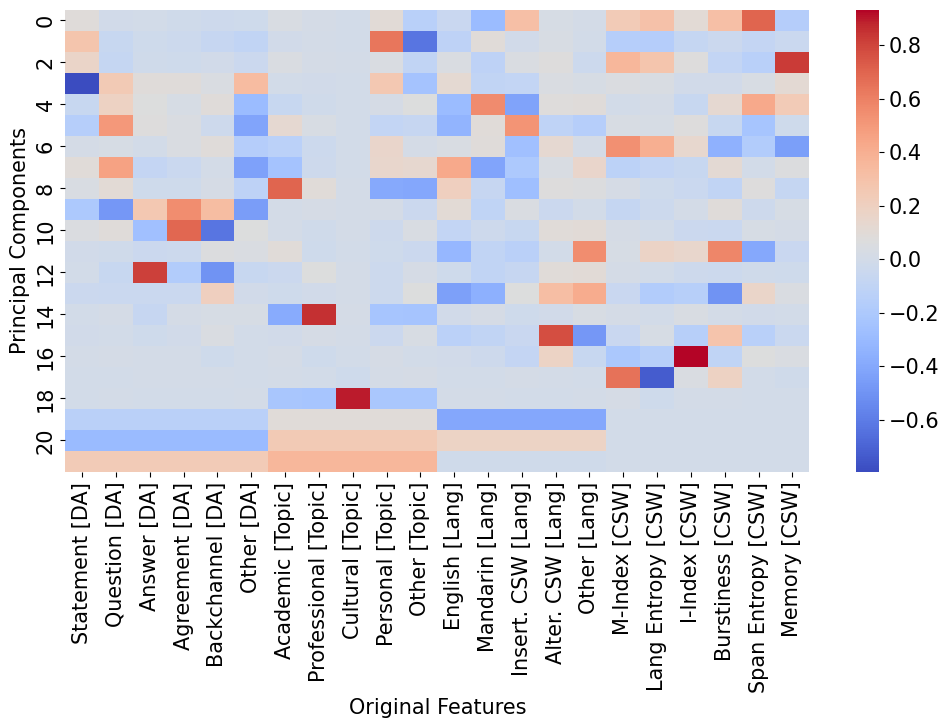}
    \caption{Contributions of original features to each PC.}
    \label{fig:pca_matrix}
\end{figure}

Prior to clustering and identifying the most representative discourse features, we apply PCA to address the inherent redundancy in discourse features, whose time percentages sum to 1 by definition, and to prevent correlated dimensions from collectively being assigned disproportionate weight in clustering.
As shown in Figure~\ref{fig:pca_elbow}, cumulative explained variance exceeds 98\% before introducing the last 7 principal components (PCs), and the first 3 PCs are sufficient for effectively revealing structures that indicate a distinct class of informative features. Inspection of PC composition (Figure~\ref{fig:pca_matrix}) shows that memory, span entropy, statement-type DAs, and \emph{Professional} and \emph{Other} topics are the most discriminative features, while the \emph{Academic} topic, monolingual utterances, insertional CSW, M-index, and language entropy also play an important, but weaker, role.
We accordingly retain the first 10 PCs per a 90\% explained variance threshold for clustering.
This PCA reinforces our observations of Figure~\ref{fig:apf_df_corr} and confirms that temporal CSW features play a large role in discerning different types of segments, and also indicates that some manually labeled features are cleaner than others.

\begin{figure}[t]
    \centering
    \includegraphics[width=0.95\linewidth]{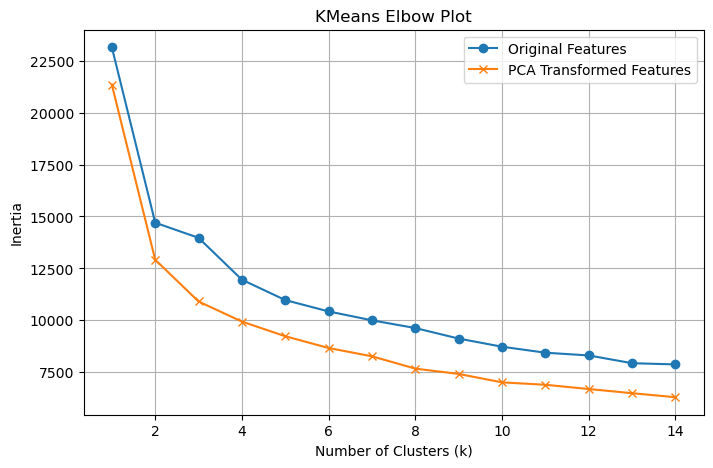}
    \includegraphics[width=0.95\linewidth]{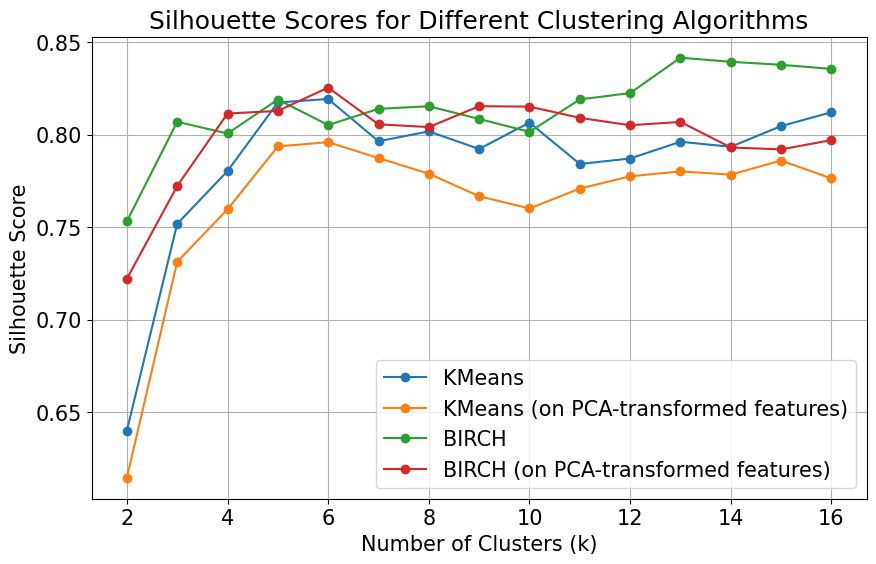}
    \caption{Elbow graph (top) and silhouette scores (bottom) from hyperparameter search in $k$-Means clustering.}
    \label{fig:kmeans_elbow}
\end{figure}

We further validate our PCA implementation by comparing clustering inertia and silhouette scores across $k$-values 
(Figure~\ref{fig:kmeans_elbow}); 
the PCA-transformed features yield a smooth elbow at $k=2-6$, corresponding to the optimal silhouette score, indicating good representativeness at moderate granularity.

\subsection{Alternative clustering algorithm comparisons}
\label{sec:app_cluster_baselines}

In addition to the partition-based approach of $k$-means clustering, we experiment with other classes of clustering algorithms to investigate whether there exists non-flat geometry in the sample space, or if the
sample space is roughly homogeneous.
From the \verb|scikit-learn| library, we select hierarchical (BIRCH), density-based (DBSCAN), and spectral clustering algorithms, all of which are optimized for medium-to-large datasets and few clusters.
Similar to $k$-means, we run these algorithms with default settings and 10 different centroid seeds, and conduct a hyperparameter search for the number of clusters using the silhouette score.

We find that DBSCAN produces nearly 1,800 density-based clusters even for very small $\epsilon = 0.0001$, rendering it unusable on our dataset. Spectral clustering yields silhouette scores consistently below 0.3,
and BIRCH yields comparable, but slightly poorer, results relative to those we obtain using $k$-means. Therefore, we omit these alternative clustering methods from our pipeline and main body of results, focusing on the $k$-means approach.

\subsection{Full cluster composition}
\label{sec:app_full_cluster_comp}

Table~\ref{tab:cluster_components_table} reports the top feature deviations for each cluster, calculated as the difference between the cluster centroid and the global mean for each dimension. These values reflect the degree to which each feature distinguishes a given cluster from the overall corpus distribution.

\begin{table}[htbp]
    \centering
    \begin{tabular}{lr}
        \toprule
        \textbf{Cluster A Feature} & \textbf{Deviation} \\
        \midrule
        \textit{Other} Topic       & 0.634879           \\
        \textit{Personal} Topic    & -0.576637          \\
        Language Entropy           & 0.507084           \\
        Burstiness                 & 0.472085           \\
        I-Index                    & 0.458665           \\
        M-Index                    & 0.412818           \\
        Span Entropy               & 0.360950           \\
        Mandarin                   & -0.239085          \\
        Insertional CSW            & 0.182763           \\
        Memory                     & -0.119666          \\
        \bottomrule
    \end{tabular}
    \begin{tabular}{lr}
        \toprule
        \textbf{Cluster B Feature} & \textbf{Deviation} \\
        \midrule
        \textit{Other} Topic       & -1.176975          \\
        \textit{Personal} Topic    & 0.970705           \\
        Language Span              & 0.769527           \\
        Insertional CSW            & 0.740505           \\
        Mandarin                   & -0.705015          \\
        Burstiness                 & 0.653799           \\
        Language Entropy           & 0.502126           \\
        English                    & -0.402506          \\
        M-Index                    & 0.396485           \\
        Alternational CSW          & 0.372728           \\
        \bottomrule
    \end{tabular}
    \begin{tabular}{lr}
        \toprule
        \textbf{Cluster C Feature} & \textbf{Deviation} \\
        \midrule
        Burstiness                 & -1.489384          \\
        Span Entropy               & -1.438270          \\
        Language Span              & -1.374271          \\
        Insertional CSW            & -1.120075          \\
        M-Index                    & -1.104406          \\
        I-Index                    & -1.083774          \\
        Mandarin                   & 1.015313           \\
        \textit{Other} Topic       & 0.824233           \\
        \textit{Personal} Topic    & -0.700233          \\
        English                    & 0.600700           \\
        \bottomrule
    \end{tabular}
    \begin{tabular}{lr}
        \toprule
        \textbf{Cluster D Feature} & \textbf{Deviation} \\
        \midrule
        Mandarin                   & 1.527334           \\
        Burstiness                 & -1.489384          \\
        Span Entropy               & -1.438270          \\
        Language Span              & -1.384959          \\
        \textit{Personal} Topic    & 1.138846           \\
        M-Index                    & -1.115530          \\
        I-Index                    & -1.115146          \\
        Insertional CSW            & -1.113114          \\
        \textit{Other} Topic       & -0.978466          \\
        Memory                     & 0.529495           \\
        \bottomrule
    \end{tabular}
    \caption{Composition report for each of the four clusters. Calculations are based on the deviation of the mean of in-cluster data points from that of the global set.}
    \label{tab:cluster_components_table}
\end{table}

\subsection{Ablation analysis on CSW features}
\label{sec:app_ablation}

\begin{figure}[t]
    \centering
    \includegraphics[width=0.95\linewidth]{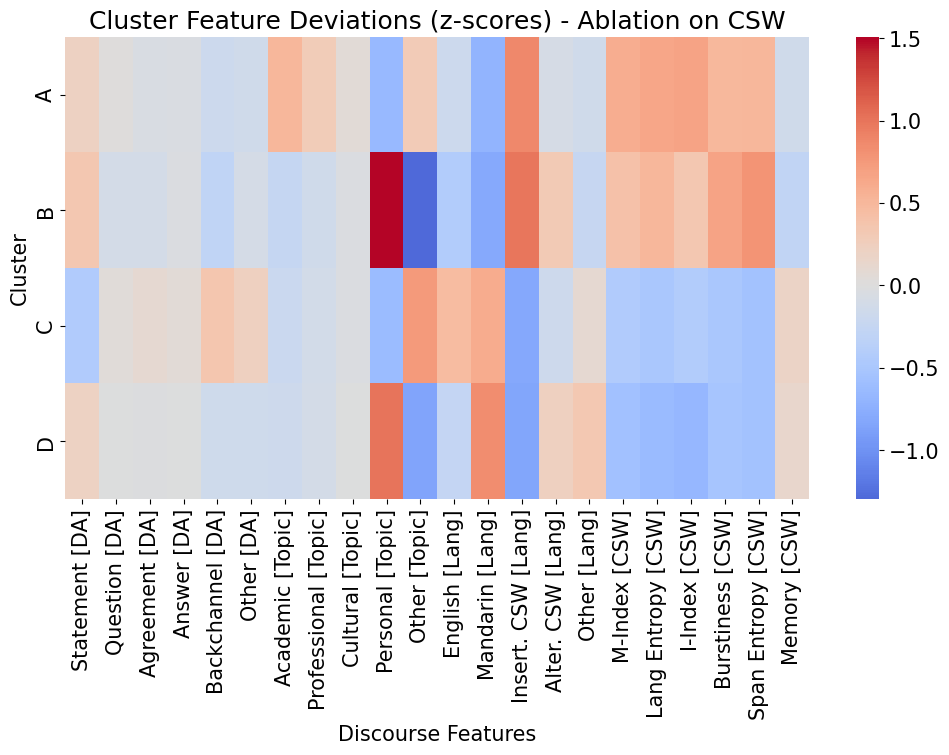}
    \caption{Visualized components of the four clusters using CSW-ablated discourse features.} 
    \label{fig:cluster_components_ablation}
    \vspace{-4mm}
\end{figure}

To assess whether the discourse states we uncover are driven primarily by discourse topic and DA labels rather than multilingual style, we rerun clustering without CSW metrics.
The resulting partitions are notably less structured and interpretable (Figure~\ref{fig:cluster_components_ablation}), as distinctions between \textit{Personal} and \textit{Other} topics weaken noticeably.
More importantly, overall feature deviations are considerably smaller, especially for less-pronounced clusters, with cluster-wise average of absolute $z$-scores of $A = 0.600$, $B = 0.774$, $C = 0.571$, $D = 0.682$, a 21\% reduction compared to those when CSW features are included ($A = 0.396$, $B = 0.669$, $C = 1.075$, $D = 1.183$).
This suggests that CSW features contribute independently to the organization of discourse states rather than merely reflecting topical or dialogic variation, and accordingly play an important role in structuring information flow.
This ablation experiment therefore supports the representativeness of both the pre-clustering feature set and the cluster assignments.

\subsection{Cluster transition sequence frequencies}
We present all cluster transition sequences that occur more than 20 times within the data in Table~\ref{tab:cluster_freqs}.
We further highlight all the ``C-B-A'' subsequences as the most common triple-Type pattern, which occurs 213 times in total.
Case-by-case inspection of the data suggests that these patterns tend to co-occur with boundaries between semantic themes, which correspond to and go beyond the five Topic category labels used throughout the paper.\footnote{Further details about higher-order trends, including how often each discourse state, i.e., Type, dominates, and co-occurrence patterns is available in Tables~\ref{tab:cluster_trends} and \ref{tab:cluster_cooccurrence}.}

Based on the $z$-score-based cluster decomposition in Figure~\ref{fig:cluster_components}, speakers are likely to follow a low-CSW backchannel segment with a high-CSW forward-channel segment.
Since each segment is 5 seconds long, this pattern involving the C-B-A subsequence marks a measurable fluctuation in informativeness: the C-type segment represents a near-floor of propositional content (a monolingual,\footnote{The monolingual nature of C-type segments may be realized in either English or Mandarin: while Section~\ref{sec:5.2a} highlights English prevalence as one feature of Cluster C, Table~\ref{tab:cluster_components_table} shows that it carries positive deviations on both languages (+0.601 and +1.015 respectively), and its primary defining characteristics are strongly negative CSW metrics and \textit{Other} topic elevation rather than language of production per se.} functionally minimal turn) while the subsequent B-type segment brings a sharp uptick as content-bearing, often code-switched, discourse resumes before settling back into backchannel-heavy interaction.

For all three prominent cases illustrated below, we present the ``C-B'' segment pair within an ``A-A-C-B-A'' transition in each of the following seven examples.
To avoid overloading the capital-letter notation, the two speakers are hereafter referred to as Alice and Bob.

\textbf{(A)} One common, qualitatively salient pattern is to bring up a new theme when the old one goes cold. The following example is drawn from manually inspecting the corpus:

\begin{enumerate}
    \item {[}Alice:{]} ``ok...'' \\
          {[}Bob:{]} ``\zh{那么 你 我 以前 的} roommate \zh{就是 你 现在 的} roommate \zh{怎样 很久没 有 他 的} news \zh{了}'' \\
          Here, Bob responds to a pause in conversation (``\textit{So... my old roommate, who is now your roommate... how is he doing? I haven't heard any news from him in ages.}''). This exchange illustrates the informativeness floor-to-peak trajectory most directly. Alice's brief acknowledgment constitutes a C-type segment: monolingual, bearing little informational content, and serving only to signal interactional availability. Bob's response immediately transitions to a B-type configuration: insertionally code-switched (``roommate'', ``news'') on a \textit{Personal}-topic and fully statement-bearing,  before the conversation returns to an A-type exchange of CSW backchannels as the new topic settles. The cluster sequence thus captures a structured, not incidental, rise in informativeness at the moment of topic reintroduction.


\end{enumerate}

\textbf{(B)} Another qualitatively interesting case is when the other speaker is recovering from thinking, talking to a third party, or performing a physical action. Examples drawn from manually inspecting the corpus include:

\begin{enumerate}
    \item {[}Alice:{]} ``\zh{呃 没 好像 有 听 过}'' \\
          {[}Bob:{]} ``\zh{我 在 月 我们 在 讲 月饼} mister \zh{你 跟 我们 讲} luncheon meat \zh{跟} ham \zh{我 就}'' \\
          Here, Alice tries to recall something (``\textit{Uh... no... No I think I've heard of it.}'') followed by Bob specifying it more clearly (``\textit{Earlier this month—when we were discussing mooncakes—you, Mister, told us all about luncheon meat and ham. So I...}''). Alice's hedged recall functions as a C-type segment: it is monolingual, semantically thin, and oriented toward interactional repair rather than contributing content. The informativeness of the exchange effectively bottoms out at this turn. Bob completes such a repair with a clarifying response that constitutes a B-type recovery: specific, on a \textit{Personal} topic, and code-switched,  reinstating a moderate-to-high level of informativeness before the sequence closes.

    \item {[}Alice:{]} ``\zh{什么 看 看 照片}''\\
          {[}Bob:{]} ``\zh{就是 都 是 都 是 我 那天 看 的 那个} topic \zh{是} dessert \zh{就是 好几个 产品 的 那个 甜点}'' \\
          Here, Alice says, ``\textit{What? Let me see the photos.}'' Bob shows them and responds, `\textit{It’s just—well, it’s actually that topic I was reading the other day. Desserts, that is. Specifically, it was about those sweet treats involving several different products.}'' Alice's request is, again, C-type in its discourse-functional profile: it merely prompts an action with minimal content-bearing. Bob's elaboration about the dessert topic is explicitly B-type, introducing specific content and thematic focus. The transition is notable because the informativeness recovery here is initiated not by a theme change but by a content-bearing expansion of the immediately preceding referent, here through an action, illustrating that B-type segments can follow C-type ones within a single conversational thread as well as across thematic boundaries.

\end{enumerate}

\textbf{(C)} The most structurally transparent case of the C-B-A arc of informativeness occurs when the C-type segment is occupied by a minimal backchannel, which confirms receipt of the prior turn without advancing its informational content. In each case below, the responding speaker treats the backchannel as an invitation to elaborate or reiterate, producing a B-type burst of content-bearing discourse that registers as a sharp, brief increase in informativeness before the exchange typically returns to an A-type configuration.

\begin{enumerate}

    \item {[}Alice:{]} ``hmm... is it?'' \\
          {[}Bob:{]} `\zh{她 是 什么 李咏娴 什么} aloha \zh{什么 什么 什么 之类 的 我 认真 地 在 告诉 你 她 的 名字 里面 真的 有} aloha''\\
          Here, Bob reiterates that a third-party's name includes a specific word (``\textit{She’s—what is it?—Li Yongxian Aloha... or something like that. I’m being completely serious when I tell you her name actually has "Aloha" in it.}''). Bob's reiteration is a typical B-type segment: it is a statement of non-opinion on a specific \textit{Personal} topic, with insertional code-switching ("Aloha") integrated into otherwise Mandarin-dominant speech. The backchannel that precedes it functions as a C-type floor: it occupies a 5-second window with near-zero informativeness, implying that Alice is skeptical of this new piece of information and, therefore, making the contrast with the following B-type segment when Bob reiterates their claim especially pronounced.

    \item {[}Alice:{]} ``oh, uh-huh...'' \\
          {[}Bob:{]} ``\zh{两 两 三 小时 对 你 就 是 妳} afternoon \zh{去 的 时候 他 就是 给 妳} afternoon \zh{的} time slot \zh{就是 十二点 到 三点 然后 妳 下午茶 妳} high tea\zh{的话 就是 找} high tea \zh{的 时间 对}'' \\
          Here, Bob produces an Offer-type dialogue act (``\textit{It’s typically a two-to-three-hour window. If you go in the afternoon—specifically, when you book an afternoon slot—they assign you a specific time block, usually from 12:00 PM to 3:00 PM. So, if you’re planning to have afternoon tea—or "high tea"—you simply need to look for a time slot designated for that service. That’s how it works.}''). The informational asymmetry here is noteworthy: Bob's elaboration is dense with specific, procedural content (time slots, the 12–3 PM window, the "high tea" designation), marking it as a high-informativeness B-type segment. The minimal backchannel preceding it served to maintain the floor without contributing to the topic's development, keeping informativeness suppressed just long enough to invite the subsequent expansion.

    \item {[}Alice:{]} ``oh yeah?'' \\
          {[}Bob:{]} ``\zh{可以 可以 可以} game design one of it \zh{是 这个} aspects \zh{我 朋友 也 是 要 去} because then animation \zh{也 是 可以} you know \zh{那种}''\\
          Bob reiterates using a statement of non-opinion (``\textit{Absolutely—yes, definitely. Game design is one of those fields where—well, it’s one of those aspects that my friend is actually planning to pursue as well. That’s because then animation could also..., you know—that kind of thing.}'') that affirms and extends a theme the interlocutor appeared to register only minimally. The code-switched insertions ("game design", "aspects", "animation", "you know") are characteristic of B-type segments, which show elevated insertional CSW alongside \textit{Personal} or \textit{Professional} topic engagement. The backchannel that precedes it held informativeness near the C-type floor, and the reiteration represents the conversation's attempt to re-escalate topical engagement.

    \item {[}Alice:{]} ``really?'' \\
          {[}Bob:{]} ``\zh{有 我 比较 喜欢 便宜 十块 我} afford \zh{到 三十块 太 夸张 了}'' \\
          Bob elaborates using a statement of opinion (``\textit{Yes, I actually prefer the cheaper options—around ten yuan is something I can afford. Thirty yuan is just way too excessive.}''). This example illustrates the C-B-A arc in its most compact form. The opinion statement that constitutes the B-type segment is informatively dense relative to its predecessor; it introduces a price comparison, a first-person evaluative stance, and a judgment, before the conversation returns to A-type interactional behavior. The brevity of the backchannel and the directness of the elaboration reflect the pattern at its clearest: a monolingual receipt token creates the conditions for a short, focused burst of content-bearing discourse.

\end{enumerate}

The C-B-A patterns discussed above arise against a backdrop of sustained interaction dominated by A-type segments. To ground the comparison, we present representative examples of some of the most prevalent transition types in Table~\ref{tab:cluster_freqs}, which together illustrate the low-informativeness baseline that constitutes the majority of SEAME conversation over time and against which topic-boundary fluctuations stand out as meaningful deviations.


\textbf{(D)} The most frequent single transition pattern in the corpus, with 224 instances, consists of five consecutive A-type segments (A-A-A-A-A). These extended runs are characterized by rapid code-switched backchanneling, short interjections, and reactive exchanges with minimal propositional content, producing a sustained floor of low informativeness in which CSW functions primarily as an interactional resource rather than a vehicle for content development. The following example is drawn from manually inspecting the corpus:


\begin{enumerate}

    \item {[}Bob:{]} ``\zh{还 不错 跟 马来西亚 差太多 太 fragile 了 而且 十块 不会}'' \\
          {[}Bob:{]} ``\zh{如果 是 student price 的话 weekdays 天 说 了 那么 久 才 十三 分钟}'' \\
          {[}Alice:{]} ``\zh{十块 也 很 也 没有 很 cheap 还好}'' \\
          {[}Bob:{]} ``\zh{no~ normal price 是 thirty dollars}'' \\
          {[}Bob:{]} ``\zh{recess week 回去 要 做 什么 你 要 陪 我 去 买 衣服 然后 唱 k.}'' \\
          Here, Bob evaluates a cable car experience, comparing it unfavorably to a Malaysian equivalent and narrating its pricing (``\textit{Not bad, but way too different from Malaysia -- too fragile, and for 10 dollars, it's not really worth it...}''; ``\textit{If it's the student price -- and after all that talking about rates on weekdays -- it turns out to be only thirteen minutes long.}''). Alice's lukewarm reply (``\textit{Ten dollars isn't exactly cheap -- it's just okay.}'') prompts a brief correction (``\textit{No, the normal price is thirty dollars}''), after which Bob abruptly pivots to holiday plans (``\textit{During recess week you have to come with me to buy clothes, and then we'll go karaoke}''). Despite nominally touching on prices and plans, all five turns are A-type: each is short, highly code-switched, and oriented toward reactive evaluation rather than sustained topic development. Bob's pricing commentary is fragmented and self-interrupting, resembling thinking-aloud more than statement-making, and the dense insertional English terms ("fragile", "student price", "weekdays", "normal price", "thirty dollars") reflect the CSW burstiness that is characteristic of Cluster A. Alice's reply contributes minimal new content, functioning as an agreement with some reservation that redirects rather than advances the topic. Bob's abrupt pivot to holiday plans illustrates a further A-type trait: topic-shift attempts that are not taken up by the other speaker remain conversationally inert, with neither speaker elaborating long enough to elevate the exchange to B-type. The sustained low informativeness of the sequence directly sets the stage for the C-B-A arc in Example C-4, where the same pricing topic resurfaces with greater propositional focus as a B-type opinion from Bob.


\end{enumerate}

\textbf{(E)} Also highly prevalent are sequences in which a single B-type segment appears within an otherwise A-type run (e.g., B-A-A-A-A, $n=111$; A-A-A-B-A, $n=121$), representing a brief content-bearing episode surrounded by sustained backchanneling. These sequences reveal how informativeness fluctuates locally: the B-type segment briefly elevates propositional density before the conversation resettles into A-type behavior, without triggering the fuller topic-reorientation arc characteristic of C-B-A boundaries.


\begin{enumerate}

    \item {[}Alice:{]} ``\zh{so that's why 他 可能 那个 手续 那 procedure 可能 比较 长 一点 到 现在 还 没 拿到 p. r. so in the mean}'' \\
          {[}Bob:{]} ``\zh{then 他 的 态度 好像 毕业 了 跟 毕业 之前 有 一个 对}'' \\
          {[}Bob:{]} ``\zh{dramatic change 那 他 最近 还有 在 change 的}'' \\
          {[}Alice:{]} ``\zh{他 他 你 说 的 change 是 in what sense like 他 的}'' \\
          {[}Bob:{]} ``\zh{穿 衣服 样子 outlook then 思想}'' \\
          This excerpt follows Example A-1, in which Bob asked for an update on Alice's roommate. Alice's opening turn constitutes the B-type segment of this sequence: it is on a \textit{Personal} topic, code-switched, and propositionally specific, introducing the roommate's pending permanent residency application as a new content thread (``\textit{So that's why he might -- those procedures, that process -- might take a bit longer. He still hasn't gotten his P.R., so in the meantime...}''). The surrounding turns, in contrast, are characteristically A-type: highly code-switched, short, and oriented toward reaction rather than content development. Bob's contributions fragment the topic into brief evaluative observations (``\textit{Then his attitude seemed to change after graduation}''; ``\textit{Dramatic change, even. He's been in a change lately.}''), and Alice's follow-up (``\textit{What do you mean by change -- in what sense, like his...}'') functions more as a backchannel in question form than a content-bearing inquiry, consistent with A-type behavior. The sequence illustrates how a B-type segment arises and quickly dissolves within predominantly A-type interaction: the elevated informativeness is local and brief, and the conversation resettles into low-information, high-CSW behavior on the same temporal scale, without the monolingual C-type bridge that characterizes true topic-boundary transitions.


    \item {[}Bob:{]} ``\zh{难吃 根本 是 骗人 钱 的 超级 贵 forty dollars 然后}'' \\
          {[}Alice:{]} ``\zh{你 自己 你 那 时候 也 是 讲 什么 \#kuishinbo\# 很 suck up}'' \\
          {[}Bob:{]} ``\zh{对 就 一般 的 脸 路上 shopping centre 会 看到 的 脸}'' \\
          {[}Alice:{]} ``\zh{他们 那天 在 那个 什么 orchard road 那边 那个 g. two thousand 有 t. 台 所以 就 有 很多 外国 model 我 还 没有 看到 照片 他们 说 很帅}'' \\
          {[}Alice:{]} ``\zh{food court 会 看到 的 脸 然后 只能 吃 两个 小时}'' \\
          This excerpt precedes Example C-2, in which Bob gave Alice a tip on booking high tea. The exchange is predominantly A-type throughout: speakers produce highly code-switched, loosely connected evaluations of a dining experience, trading brief reactions and short interjections rather than developing a sustained topic. Bob's opening complaint (``\textit{It was terrible -- basically a rip-off, super expensive, forty dollars, and then...}'') and his follow-up observation (``\textit{Right, just ordinary faces you'd see walking down the street, at a shopping center}'') are characteristic A-type turns: evaluative but short, with high insertional CSW and limited topical elaboration. Alice's longer turn, in which she describes a modeling event on Orchard Road (``\textit{They were at that place the other day, you know -- G2000 on Orchard Road -- there were a lot of foreign models. I haven't seen the photos yet, but apparently they were very good-looking}''), represents a momentary B-type shift: it introduces a specific personal observation with more propositional content and thematic focus than the surrounding turns. Alice's closing remark (```\textit{Food-court faces -- and you can only eat for two hours}'') immediately returns the sequence to A-type, collapsing the brief content thread back into a reactive one-liner with high CSW and minimal informativeness. Together, the exchange illustrates the kind of A-type-heavy conversational state that precedes a C-B-A topic boundary: informativeness is at a sustained low, code-switching is frequent and interleaved, and neither speaker develops a topic so much as trades fragmented observations. The informativeness surge in the subsequent Example C-2 is made more legible through contrast with this baseline.


\end{enumerate}

\begin{table*}[t]
    \centering
    \begin{tabular}{lr|lr|lr|lr}
        \toprule
        \textbf{Pattern} & \textbf{Count} & \textbf{Pattern}           & \textbf{Count} & \textbf{Pattern}           & \textbf{Count} & \textbf{Pattern}           & \textbf{Count} \\
        \midrule
        AAAAA            & 224            & BABBB                      & 57             & A\underline{\textbf{CBA}}B & 35             & CBBAA                      & 25             \\
        AABAA            & 125            & BBBBA                      & 56             & ACAAB                      & 34             & CABAA                      & 25             \\
        ABAAA            & 125            & AACAA                      & 55             & ABAAC                      & 34             & BB\underline{\textbf{CBA}} & 25             \\
        AAABA            & 121            & ABBBB                      & 54             & ABACA                      & 33             & BBBCB                      & 25             \\
        AAAAB            & 114            & ABBAB                      & 54             & AABCB                      & 31             & CAAAB                      & 25             \\
        BAAAA            & 111            & ABABB                      & 52             & B\underline{\textbf{CBA}}A & 31             & CCAAA                      & 24             \\
        BABAA            & 101            & ACAAA                      & 51             & CAABA                      & 31             & \underline{\textbf{CBA}}BB & 23             \\
        ABAAB            & 94             & AAACB                      & 51             & BAAAC                      & 30             & CAACA                      & 23             \\
        BAABA            & 89             & BABBA                      & 50             & AABCA                      & 30             & ABCBB                      & 22             \\
        BAAAB            & 87             & BBAAB                      & 49             & BABCB                      & 30             & BCBCB                      & 22             \\
        AABAB            & 72             & AA\underline{\textbf{CBA}} & 48             & AABBC                      & 30             & ABACB                      & 22             \\
        ABABA            & 72             & AABBB                      & 45             & ACABA                      & 29             & AACCA                      & 22             \\
        AAAAC            & 70             & BBBAA                      & 44             & BACAA                      & 29             & AAACC                      & 22             \\
        BBAAA            & 68             & BBABB                      & 44             & ABBCB                      & 28             & \underline{\textbf{CBA}}BC & 21             \\
        BBABA            & 68             & B\underline{\textbf{CBA}}B & 43             & BAACA                      & 28             & \underline{\textbf{CBA}}AB & 21             \\
        AAABB            & 68             & AAACA                      & 42             & ACACA                      & 28             & BCBBB                      & 21             \\
        AABBA            & 65             & ABBBA                      & 40             & BCAAA                      & 27             & ACAAC                      & 21             \\
        CAAAA            & 64             & AABAC                      & 39             & AACAB                      & 27             & DAAAA                      & 21             \\
        BBBBB            & 62             & \underline{\textbf{CBA}}BA & 39             & AACBB                      & 27             & ACCAA                      & 21             \\
        BBBAB            & 59             & AB\underline{\textbf{CBA}} & 37             & BA\underline{\textbf{CBA}} & 27             & CAACB                      & 20             \\
        ABBAA            & 59             & AAABC                      & 36             & ABCAA                      & 26             & BAABC                      & 20             \\
        BAABB            & 58             & \underline{\textbf{CBA}}AA & 36             & CB\underline{\textbf{CBA}} & 26             & CBBBA                      & 20             \\
        BABAB            & 58             & A\underline{\textbf{CBA}}A & 35             & BCBBA                      & 25             & AABAD                      & 20             \\
        \bottomrule
    \end{tabular}
    \caption{Cluster transition sequence frequency counts, cut off at 20, with all ``CBA'' subsequences highlighted.}
    \label{tab:cluster_freqs}
\end{table*}

\begin{table}[t]
    \centering
    \begin{tabular}{lr}
        \toprule
        \textbf{Pattern} & \textbf{Count} \\
        \midrule
        A dominates      & 3557           \\
        B dominates      & 2536           \\
        C dominates      & 1642           \\
        D dominates      & 573            \\
        \midrule
        \{A, B, C\}      & 2395           \\
        \{A, B\}         & 2159           \\
        \{A, C, D\}      & 716            \\
        \{A, B, C, D\}   & 715            \\
        \{A, B, D\}      & 647            \\
        \{A, C\}         & 639            \\
        \{B, C\}         & 260            \\
        \{B, C, D\}      & 230            \\
        \{A\}            & 224            \\
        \{A, D\}         & 140            \\
        \midrule
        3A, 2B           & 775            \\
        3A, 1B, 1C       & 653            \\
        2A, 2B, 1C       & 601            \\
        4A, 1B           & 596            \\
        3B, 2A           & 518            \\
        3B, 1A, 1C       & 390            \\
        2A, 2C, 1B       & 330            \\
        2B, 2C, 1A       & 286            \\
        2A, 1B, 1C, 1D   & 285            \\
        4A, 1C           & 282            \\
        \bottomrule
    \end{tabular}
    \caption{Summary of higher order trends, including (1) how often each Type dominates a window, (2) frequency of Type sets, and (3) frequency of Type counts.}
    \label{tab:cluster_trends}
\end{table}

\begin{table}[t]
    \centering
    \begin{tabular}{lr}
        \toprule
        \textbf{Pattern} & \textbf{Count} \\
        \midrule
        ABA              & 517            \\
        BAA              & 507            \\
        AAB              & 498            \\
        BAB              & 386            \\
        BBA              & 322            \\
        ABB              & 312            \\
        AAC              & 271            \\
        CAA              & 259            \\
        ACA              & 246            \\
        BCB              & 194            \\
        \midrule
        CBA              & 213            \\
        ACB              & 201            \\
        ABC              & 171            \\
        BAC              & 157            \\
        BCA              & 131            \\
        CAB              & 116            \\
        CDA              & 88             \\
        DAC              & 71             \\
        ACD              & 71             \\
        DCA              & 71             \\
        \bottomrule
    \end{tabular}
    \caption{Summary of common (1) double-Type and (2) triple-Type co-occurrences.}
    \label{tab:cluster_cooccurrence}
\end{table}

\subsection{Linear mixed effects model analysis}
\label{sec:app_lme}

We explore the contribution of individual features with a linear mixed-effects (LME) model, using the MixedLM model provided in \verb|statsmodels| combined with ReML optimization.
We set discourse cluster membership as the outcome, acoustic-prosodic features as fixed effects, and the proportion of tokens uttered by the first speaker as a random effect.
The model reveals that jitter and shimmer are the most significant acoustic-prosodic predictors of cluster membership, with higher values corresponding to the more informative Clusters B and D (avg. $\beta = -1.976$, $SE = 0.391$, $p < 0.001$ for jitter; avg. $\beta = 1.201$, $SE = 0.352$, $p = 0.001$ for shimmer).
We also confirm that speakers have little effect on cluster assignment (random intercept variance = $0.019$ relative to residual $0.754$).
Overall, the model achieves $R^2 = 0.47$ for all group variables, suggesting that acoustic-prosodic features capture some variance associated with discourse-state membership, particularly through jitter and shimmer, but remain insufficient to fully recover the higher-level discourse structure identified through multilingual and discourse  features.

These results are broadly consistent with our neural model findings in showing that acoustic-prosodic features carry meaningful but partial information about discourse cluster membership, and that certain prosodic dimensions (particularly jitter and shimmer) are the primary acoustic correlates of discourse structure, consistent with the patterns highlighted in Figure~\ref{fig:apf_df_corr}, though the higher $R^2$ of the LME relative to the neural model correlations likely reflects the LME's direct optimization for cluster membership as a categorical outcome, rather than the continuous graph embedding prediction task our neural models address.
\subsection{Additional validation of informativeness}
\label{sec:app_validation}

\subsubsection{Comparison to established proxies}

We further evaluate our embedding vectors, interpreted as a discourse-level representation of informativeness, against established transcript-based proxies such as type-to-token ratio (TTR) and lexical density (LD).
For each segment, we calculate TTR as the ratio of unique words to total words, and LD as the ratio of content to function words, where content words are defined as those tagged as noun, verb, adjective, or adverb by an Averaged Perceptron Part-of-Speech Tagger provided in \verb|nltk|, implemented with default settings.
The embeddings show strong positive correlations with both measures (Pearson’s $r=0.60$ for TTR and $r=0.65$ for LD). Consistent with our interpretive labeling, Clusters B and D, which are more statement-heavy and topically specific, exhibit higher TTR and LD than the more backchannel-heavy Clusters A and C.



\subsubsection{Topic prediction task}

We additionally evaluate our informativeness representations through a topic-prediction task, using an MLP with hidden dimensions 64 and 32 (similar to that in Section~\ref{sec:5.3}) and a train/test split of 80/20.
Using the learned embeddings, we achieve 78\% accuracy in predicting topic labels, representing a 14\% improvement over a baseline using only acoustic-prosodic features. Most prediction errors occur near transitions between more forward-channel-heavy topics (\textit{Academic}, \textit{Professional}, \textit{Cultural}) and more backchannel-heavy topics (\textit{Personal}, \textit{Other}). These results suggest that the learned representations capture topic-related conversational structure beyond acoustic-prosodic cues alone, further supporting the validity of our discourse-state informativeness interpretation.


\end{document}